\PassOptionsToPackage{table}{xcolor}
\documentclass{article}

\usepackage[T1]{fontenc}
\usepackage{iclr2027_conference,times}

\usepackage{amsmath,amsfonts,bm}

\def\eqref#1{equation~\ref{#1}}

\def\1{\bm{1}}

\DeclareMathAlphabet{\mathsfit}{\encodingdefault}{\sfdefault}{m}{sl}
\SetMathAlphabet{\mathsfit}{bold}{\encodingdefault}{\sfdefault}{bx}{n}

\usepackage{hyperref}
\usepackage{etoc}
\usepackage{needspace}
\usepackage{placeins}
\usepackage{url}
\usepackage{amssymb,amsthm}
\usepackage{booktabs}
\usepackage{multirow}
\usepackage[table]{xcolor}
\usepackage{graphicx}
\usepackage{subcaption}
\usepackage{enumitem}
\usepackage{algorithm}
\usepackage{algorithmic}

\DeclareRobustCommand{\rev}[1]{#1}
\DeclareRobustCommand{\revcolor}{}

\definecolor{litecarow}{HTML}{E3EEFA}
\definecolor{litecaShade}{gray}{0.88}

\newtheoremstyle{litecathm}
  {6pt plus 2pt minus 1pt}
  {6pt plus 2pt minus 1pt}
  {\itshape}
  {}
  {\bfseries}
  {.}
  {5pt plus 1pt minus 1pt}
  {}

\theoremstyle{litecathm}
\newtheorem{assumption}{Assumption}

\title{LiteCa: Memory-Efficient Feature Caching for Diffusion Acceleration}

\author{%
\textbf{Mian-Heng Shan} \quad
\textbf{Cheng-De Fan}\thanks{Equal contribution.} \quad
\textbf{Cheng-Yu Yang}\textsuperscript{*} \\
\textbf{Cheng-Kuan Lin} \quad
\textbf{Yu-Chee Tseng} \quad
\textbf{Yu-Lun Liu} \\[4pt]
\textnormal{Department of Computer Science, National Yang Ming Chiao Tung University}
}

\iclrfinalcopy

\hypersetup{
  colorlinks=false,
  pdfborder={0 0 1},
  citebordercolor={0 1 0},
  pdftitle={LiteCa: Memory-Efficient Feature Caching for Diffusion Acceleration},
  pdfauthor={Mian-Heng Shan, Cheng-De Fan, Cheng-Yu Yang, Cheng-Kuan Lin, Yu-Chee Tseng, Yu-Lun Liu}
}

\begin{document}

\maketitle
\newcommand{\LiteCaUnlinkedPageText}[1]{%
  \ifdefined\XeTeXversion\leavevmode\fi
  #1%
  \ifdefined\XeTeXversion\fi
}
\lhead{\LiteCaUnlinkedPageText{Preprint. Under review}}
\fancyfoot[C]{\LiteCaUnlinkedPageText{\thepage}}

\begin{abstract}
Feature caching accelerates Diffusion Transformers (DiTs) by reusing intermediate features across timesteps. Recently, forecasting-based methods have shown that module features evolve predictably across timesteps, enabling temporal extrapolation for feature forecasting. However, storing module-level features and their historical states introduces substantial cache memory overhead. To solve this problem, we propose \textbf{LiteCa}, a training-free and plug-and-play memory-efficient feature caching framework. We observe that the Adaptive Layer Normalization (AdaLN) modulation parameters exhibit a low-rank structure, enabling LiteCa to build a more compact cache representation with an adjustable rank for different memory budgets. We further introduce Test-Time Correction to improve generation quality without changing the original forecasting method. Experiments on recent DiT models show that LiteCa reduces feature-cache memory by \textbf{90--99\%} compared with module-level caching, while improving both inference speed and generation quality and achieving state-of-the-art performance. Project page: \url{https://samynhn.github.io/LiteCa/}.
\end{abstract}

\begin{figure}[h]
\centering
\vspace{-3mm}
\includegraphics[width=0.92\linewidth]{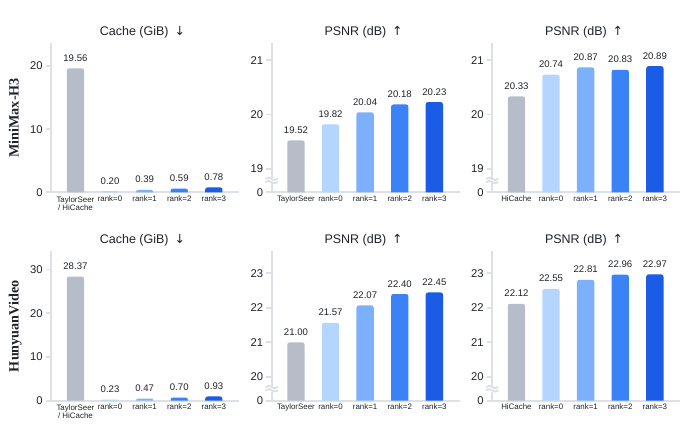}%
\vspace{-3mm}
\caption{\textbf{LiteCa substantially reduces feature-cache memory while improving generation quality.} LiteCa is applied to TaylorSeer and HiCache on MiniMax-H3 and HunyuanVideo without changing their original prediction mechanisms. Since TaylorSeer and HiCache use the same cached feature representation, cache memory is reported once for each model. Across all settings, LiteCa reduces feature-cache memory by \textbf{96--99\%} while achieving higher generation quality at every evaluated rank. Higher ranks provide further quality gains with only a small linear increase in cache memory.}
\label{fig:results_teaser}
\end{figure}

\vspace{-1mm}
\etocdepthtag.toc{mainpaper}
\section{Introduction}
\label{sec:intro}
\vspace{-1mm}

Diffusion models \citep{ho2020ddpm,rombach2022ldm} have achieved remarkable success in generative tasks, including text-to-image and video generation. Diffusion Transformers (DiTs) \citep{peebles2023dit} have further demonstrated strong generation performance. However, their iterative denoising process requires repeated execution of large neural networks across multiple sampling timesteps, resulting in substantial computational cost and inference latency. Existing acceleration methods include knowledge distillation \citep{salimans2022progressive,song2023consistency}, quantization \citep{li2024svdquant}, pruning \citep{fang2023structural}, efficient attention \citep{xi2025svg}, and token reduction \citep{bolya2023token}.

Feature caching methods \citep{ma2024deepcache,selvaraju2024fora,chen2024delta,zhao2025real,liu2411timestep,ma2026magcache} exploit the high redundancy of intermediate features across adjacent timesteps by reusing previously computed intermediate features. Further studies \citep{liu2025reusing,feng2026hicache,zheng2026forecast,zheng2025hyca,gu2026scalingcache} show that module features follow predictable temporal evolution, allowing future features to be extrapolated from historical information.

Despite reducing the computation of expensive attention and feed-forward modules, module-level caching requires storing the intermediate features of individual modules. Moreover, higher-order extrapolation requires retaining additional historical features, causing the cache memory overhead to increase substantially with the extrapolation order.
This memory-for-computation trade-off becomes a major challenge in practical deployment, where GPU memory is often limited. This issue is particularly severe for high-resolution image generation, long-term video generation, and recent DiT models with dozens of Transformer layers. In large video generation models, the cache memory overhead can reach tens of gigabytes, easily leading to out-of-memory (OOM) errors and may even require multi-GPU deployment, limiting the practical use of these methods on resource-constrained hardware.
Recent methods \citep{liu2025freqca,guan2025forecasting} reduce cache memory by merging residual features across modules into a single cache. While this design substantially reduces the number of cached features and the memory overhead, it also removes the fine-grained control of module-level caching over individual modules. This raises an important question: \emph{Can we preserve the fine-grained flexibility of module-level caching without storing the intermediate features of each module separately?}

\begin{figure}[t]
\centering
\includegraphics[width=\linewidth]{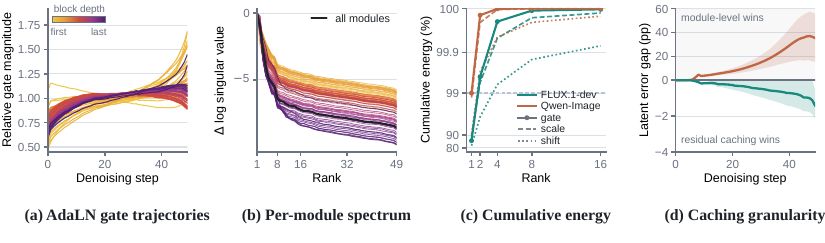}
\caption{\textbf{AdaLN modulation exhibits a strong low-rank structure, and the error difference between residual-level and module-level caching varies across models.} (a) The gates in AdaLN follow highly consistent trajectories over denoising timesteps, each curve shown relative to its own time average. (b) In addition, the singular-value spectra of individual modules also decay rapidly, indicating a strong low-rank structure in the trajectory matrix formed across modules/channels and timesteps. (c) We further analyze the effective rank of AdaLN modulation parameters on FLUX.1-dev and Qwen-Image. The cumulative energy results show that the gate, scale, and shift parameters retain most of their energy with only a few ranks, with consistent behavior across both models, suggesting that low-rank structure is a common property of AdaLN modulation across architectures. (d) Meanwhile, the relative error between residual-level and module-level caching shows different trends across models, indicating distinct advantages of the two caching granularities and motivating a unified representation that supports different caching granularities, including both residual-level and module-level caching.}
\label{fig:teaser}
\end{figure}

To address this question, we revisit the role of Adaptive Layer Normalization (AdaLN) in DiTs. Despite recent studies investigating AdaLN from various perspectives~\citep{chen2024pixart,zhu2026unveiling,gan2026unleashing}, its structure across diffusion timesteps remains underexplored. To the best of our knowledge, we are the first to reveal that AdaLN modulation parameters exhibit a strong low-rank temporal structure shared across modules and channels: only a few temporal components capture nearly all of the variation in their gate trajectories, both within individual modules and when all modules are jointly represented using a shared basis (Figure~\ref{fig:teaser}(b,c)). This low-rank structure enables a more compact representation of the gates in AdaLN. Based on this observation, we propose \textbf{LiteCa}, a plug-and-play, memory-efficient feature caching framework for existing linear extrapolation-based caching methods. LiteCa uses the low-rank structure of AdaLN to combine module features into a few aggregated feature caches and one residual feature cache. This representation unifies residual caching and module-level caching, with only a few aggregated feature caches needed to closely approximate module-level caching.

However, better approximating module-level caching does not necessarily improve generation quality. To address this, LiteCa introduces \textbf{Test-Time Correction (TTC)}, which uses the existing full-computation steps to estimate a correction coefficient and adjust the contribution of the aggregated features. This allows LiteCa to go beyond the interpolation between residual caching and module-level caching and further improve generation quality without changing the original forecasting method.

LiteCa separately controls cache capacity and feature contribution, enabling flexible rank adjustment for different memory budgets.

\begin{itemize}[leftmargin=*,itemsep=2pt]
\item \textbf{A Unified Memory-Efficient Feature Caching Framework.} We propose LiteCa, a training-free and plug-and-play feature caching framework that unifies residual caching and module-level caching within a compact representation. LiteCa substantially reduces cache memory overhead and supports flexible memory budgets.
\item \textbf{Low-Rank AdaLN with Test-Time Correction.} We reveal a low-rank structure in the AdaLN modulation parameters, which forms the basis of LiteCa's compact cache representation. We further introduce Test-Time Correction (TTC) to improve generation quality without changing the original forecasting method.
\item \textbf{General Applicability and Superior Performance.} Extensive experiments across diverse image and video generation models demonstrate the general applicability of LiteCa. LiteCa reduces cache memory overhead by \textbf{90--99\%} while also improving generation quality and inference speed.
\end{itemize}

\vspace{-1mm}
\section{Related Work}
\label{sec:related}
\begingroup
\parskip 0pt
\makeatletter
\def\paragraph{\@startsection{paragraph}{4}{\z@}{0.7ex plus 0.2ex minus .2ex}{-1em}{\normalsize\bf}}
\makeatother
\paragraph{Accelerating diffusion sampling.}
Diffusion models~\citep{sohl2015deep,ho2020ddpm,rombach2022ldm} and their transformer backbones~\citep{peebles2023dit,esser2024sd3} generate high-quality images and videos~\citep{saharia2022photorealistic,kong2024hunyuanvideo,wan2025wan} at the price of many evaluations of a large network per sample. Fewer evaluations are obtained with better solvers and schedules~\citep{song2021ddim,lu2022dpmsolver,zheng2023dpm}, straighter trajectories~\citep{lipman2023flow,liu2023rectified} or distillation~\citep{salimans2022progressive,song2023consistency,sauer2024adversarial}; cheaper evaluations through quantization~\citep{shang2023post,he2024ptqd,li2024svdquant}, pruning~\citep{fang2023structural}, token reduction~\citep{bolya2023token,kim2024token,zhang2024token,saghatchian2025cached}, dynamic width~\citep{zhao2025dynamic}, and sparse or low-bit attention~\citep{xi2025svg,zhang2025sta,yang2026sparse,zhang2025sageattention}. Token reduction is also studied for vision-language models, where visual tokens are pruned~\citep{chen2024image,xing2024pyramiddrop} or rerouted rather than removed~\citep{yang2026reroute}. Other lines reduce latency or search the sampling schedule through parallel sampling~\citep{shih2024parallel}, searched timesteps and layers~\citep{li2023autodiffusion}, multi-device parallelism~\citep{li2024distrifusion,fang2024xdit}, and causal conditioning with a four-step distilled denoiser for streaming video super-resolution~\citep{shiu2026stream}. These techniques improve sampling or per-step efficiency; feature caching skips work \emph{across} steps. LiteCa targets the memory that caching itself introduces.
\paragraph{Feature caching: from reuse to forecasting.}
Feature caching exploits the redundancy of intermediate features across adjacent timesteps~\citep[see][for a survey]{liu2025survey}. Reuse-based methods store features or residuals of one step and read them back at the following ones, for U-Nets~\citep{ma2024deepcache,li2024fasterdiffusion,wimbauer2024cache}, on U-Nets and DiTs~\citep{so2024frdiff}, and per module or block~\citep{selvaraju2024fora,chen2024delta,zhao2025real,ma2024l2c,zhu2024dip,liu2024smoothcache,liu2024tgate,sun2025unicp,zhang2025blockdance} or per token~\citep{zou2024accelerating,zou2026rethinking} of a DiT. Related approaches include spatially selective reuse~\citep{liu2026ras,silveria2025chipmunk,zheng2025compute}, temporal-difference computation~\citep{kim2025ditto}, and caching for editing~\citep{yu2024accelerating,yan2025eedit}. Much of the subsequent work decides \emph{when} to cache, replacing fixed intervals by schedules that track the change of inputs or outputs~\citep{kahatapitiya2024adacache,zhou2025easycache,liu2411timestep,chung2026seacache,bu2025dicache,gu2026scalingcache,son2026relational,adnan2025foresight}, offline schedules~\citep{gao2025lemica,chu2025omnicache,cao2026procache} or learned gates~\citep{shen2025lazydit}. Forecasting-based methods change \emph{what} is read back: they predict features or outputs from cached history with Taylor~\citep{liu2025reusing}, Hermite~\citep{feng2026hicache}, multistep or higher-order difference~\citep{yu2025abcache,cui2026predict,liu2026d2cache}, ODE~\citep{zheng2026forecast}, per-dimension~\citep{zheng2025hyca}, speculative~\citep{liu2025speca} or learned~\citep{zou2026disca} approaches, alongside feature-difference~\citep{lv2024fastercache} and residual-simulation~\citep{fang2026resca} methods, and can preserve quality at larger skip intervals. LiteCa proposes neither a schedule nor a forecasting rule: it attaches to compatible hosts whose rule is \emph{linear} in the cached history, preserves the host's schedule and forecasting rule, and therefore adds to progress on either axis.
\paragraph{Cache memory and caching granularity.}
Cache memory is set by its \emph{granularity}. Module-level methods store attention and feed-forward features, and forecasting multiplies this by the retained history, so the cache grows with the module count and the extrapolation order; on the video DiTs we evaluate it reaches tens of gigabytes. Residual caching keeps one aggregated residual for the whole stack~\citep{liu2411timestep,ma2026magcache,chung2026seacache,zhou2025easycache}: its memory does not grow with the module count, but it cannot separately reuse modules. Memory-aware methods cache a cumulative residual~\citep{liu2025freqca}, forecast the last block~\citep{guan2025forecasting}, extrapolate from a few full-step outputs~\citep{lu2026barycache}, or use linear block skipping~\citep{liu2025fastcache}. SVD-Cache~\citep{chen2026svdcache} and LearniBridge~\citep{huang2026learnibridge} use low rank for feature prediction and calibration, respectively. LiteCa also uses low-rank structure, but for reducing cache memory. It keeps module-level forecasting but replaces the $L$ per-module caches by one residual cache and a few gate-weighted aggregated caches, so residual and module-level caching are the two ends of one representation. The low-rank structure lies in the AdaLN \emph{gate trajectories}, known before denoising, rather than in the features.
\paragraph{Correcting cached features.}
Several methods correct or rescale cached features: a learned scale-and-shift~\citep{wimbauer2024cache}, offline per-block scaling~\citep{gu2026scalingcache}, low-rank parameters derived from the weights~\citep{chen2025icc}, error-optimized updates~\citep{qiu2025accelerating}, a Heun corrector~\citep{zheng2026forecast}, closed-form residual rectification~\citep{peng2025ertacache}, probe-based trajectory weights~\citep{bu2025dicache}, on-the-fly offset correction~\citep{liu2026adacorrection} or learned calibration modules~\citep{huang2026learnibridge,xie2026onlinecache}. These include offline, learned and online corrections. Fitting parameters at inference against a network's own computation also appears outside diffusion: test-time baking fits a lightweight MLP to the cross-view attention outputs of decoder-only view synthesis models~\citep{lin2026ttb}. Test-Time Correction fits, \emph{online} and only at the anchor steps the host already computes in full, a coefficient on a \emph{gate-derived} direction by linearizing the readout; the coefficient interpolates between residual and approximate module-level caching and can extrapolate beyond both, without calibration data or training.
\paragraph{AdaLN modulation in DiTs.}
AdaLN-Zero~\citep{peebles2023dit} injects the timestep through per-module scale, shift and gate vectors, and the projection accounts for a large share of the parameters~\citep{chen2024pixart}. Related designs include shared projection plus a per-block bias~\citep{chen2024pixart,wan2025wan}, cross-modal AdaLN~\citep{hacohen2026ltx}, or low-rank AdaLN~\citep{gupta2024photorealistic,agarwal2025cosmos}. AdaLN has also been studied through the gate's design~\citep{zhu2026unveiling} and its role in massive activations~\citep{gan2026unleashing}. Timestep-dependent activations also inform quantization~\citep{wu2024ptq4dit} and caching policies~\citep{liu2411timestep}. Related work also studies U-Net time-embedding quantization~\citep{huang2024tfmq}. Closest to our observation, DiMR~\citep{liu2024dimr} finds that AdaLN scale and shift of a class-conditional DiT are largely explained by two principal components over sampling steps, and replaces modulation with a time-dependent layer norm, and MTEO~\citep{cai2026mteo} finds a nearly two-dimensional original timestep embedding across timesteps. LiteCa shows that the \emph{joint} gate trajectory over all modules and channels of large text-to-image and text-to-video DiTs is captured by a few components, and uses this structure \emph{at inference} to aggregate feature caches.
\endgroup

\vspace{-1mm}
\section{Method}
\label{sec:method}

\vspace{-1mm}
\subsection{Preliminaries}
\label{sec:prelim}

\vspace{-1mm}
\paragraph{Diffusion Transformer Architecture.} DiT \citep{peebles2023dit} consists of $L$ Transformer modules, denoted by $\mathcal{F}_\ell$. AdaLN modulates each module using timestep-dependent scale $\boldsymbol{\gamma}_\ell(t)$, shift $\boldsymbol{\beta}_\ell(t)$, and gate $\mathbf{g}_\ell(t)$ ($\alpha$ in \citealp{peebles2023dit}), all in $\mathbb{R}^{C}$. Specifically,
\begin{equation}
\mathbf{f}_\ell(t)=\mathcal{F}_\ell\big((1+\boldsymbol{\gamma}_\ell(t))\odot\mathrm{LN}(\mathbf{h}_{\ell-1})+\boldsymbol{\beta}_\ell(t)\big),
\qquad
\mathbf{h}_\ell=\mathbf{h}_{\ell-1}+\mathbf{g}_\ell(t)\odot\mathbf{f}_\ell(t),
\label{eq:adaln}
\end{equation}
where $C$ is the channel width and $\odot$ denotes per-channel multiplication broadcast over tokens. Summing the residual updates across all modules gives
\begin{equation}
\mathbf{h}(t)=\mathbf{h}_{\mathrm{in}}(t)+\mathbf{r}(t),
\qquad
\mathbf{r}(t)=\sum_{\ell=1}^{L}\mathbf{g}_\ell(t)\odot\mathbf{f}_\ell(t).
\label{eq:residual}
\end{equation}

\vspace{-1mm}
\paragraph{Feature Caching.} Feature caching computes the network only at sparse \emph{anchor steps} $\mathcal{A}=\{a_1<a_2<\cdots\}$ and estimates \emph{skip-step} features by reuse or Taylor-, Hermite-, or ODE-based extrapolation \citep{liu2025reusing,feng2026hicache,zheng2026forecast}. We denote the host extrapolator by $P_t[\cdot]$ and the most recent anchor before $t$ by $a$; applying $P_t$ independently to all $L$ modules requires storing every module's history.

LiteCa assumes that the AdaLN trajectories are available before denoising and admit a low-rank approximation, and that $P_t$ is linear in its cached features. Appendix~\ref{app:method} states these conditions formally.

\vspace{-1mm}
\subsection{LiteCa}
\label{sec:liteca}
\vspace{-1mm}

\begin{figure}[t]
\centering
\includegraphics[width=\linewidth]{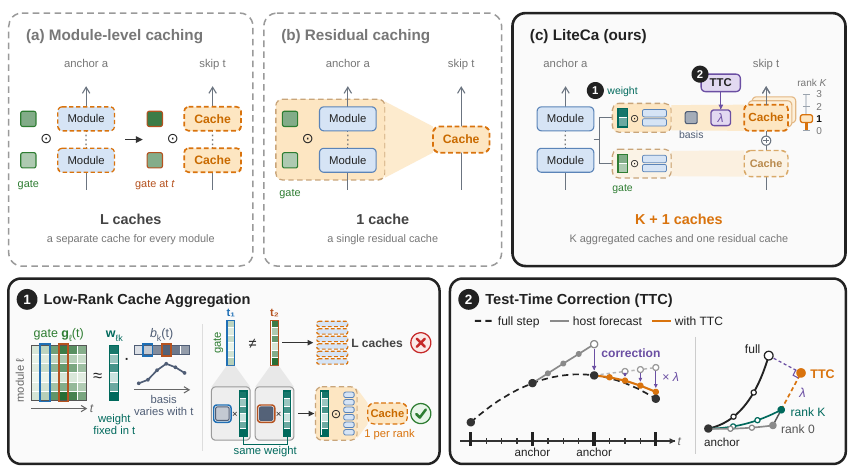}
\caption{ \rev{\textbf{LiteCa and caching granularities.} (a) Module-level caching keeps one cache per module but incurs large memory overhead. (b) Residual caching merges them into one cache but loses fine-grained module-level control. (c) LiteCa keeps the residual cache of (b) and $K$ aggregated caches, with the rank $K$ set by the memory budget. Since the AdaLN gates are low-rank, each gate trajectory $\mathbf{g}_\ell(t)$ factorizes into time-varying bases $b_k(t)$ and time-invariant module weights $\mathbf{w}_{\ell k}$ (\textcircled{\scriptsize 1}), so the module features weighted by $\mathbf{w}_{\ell k}$ can be summed into one aggregated cache per rank. A single LiteCa representation thus spans both granularities. Test-Time Correction then determines the contribution of the aggregated caches along these gate-derived directions (\textcircled{\scriptsize 2}): it computes the correction coefficients $\lambda$ at the anchor steps, which allows LiteCa to go beyond the interpolation between the two granularities and further improve generation quality without modifying the original forecasting method.}}
\label{fig:arch}
\end{figure}

LiteCa uses low-rank AdaLN gate trajectories to replace $L$ module caches with $K+1$ aggregated caches and calibrates their contributions online at existing anchor steps.

\vspace{-1mm}
\subsubsection{Low-Rank Cache Aggregation}
\label{sec:aggregation}

\vspace{-1mm}
\paragraph{Module-level caching vs.\ Residual caching.} Let $\mathbf{f}_\ell(a)$ denote the output feature of module $\ell$ at anchor step $a$, $\mathbf{g}_\ell(t)$ its AdaLN gate at skip step $t$, and $P_t[\cdot]$ the linear temporal extrapolator. Module-level caching extrapolates each module feature separately and applies the current gate, while residual caching extrapolates the aggregated residual:
\begin{equation}
\hat{\mathbf{r}}_{\mathrm{M}}(t)=\sum_{\ell=1}^{L}\mathbf{g}_\ell(t)\odot P_t\big[\mathbf{f}_\ell(a)\big],
\qquad
\hat{\mathbf{r}}_{\mathrm{R}}(t)=P_t\Big[\sum_{\ell=1}^{L}\mathbf{g}_\ell(a)\odot\mathbf{f}_\ell(a)\Big].
\label{eq:ar}
\end{equation}
By the linearity of $P_t$, their relation can be written as
\begin{equation}
\hat{\mathbf{r}}_{\mathrm{M}}(t)=\hat{\mathbf{r}}_{\mathrm{R}}(t)+P_t\Big[\sum_{\ell}\big(\mathbf{g}_\ell(t)-\mathbf{g}_\ell(a)\big)\odot\mathbf{f}_\ell(a)\Big].
\label{eq:diff}
\end{equation}
Equation~\ref{eq:diff} shows that the difference between the two caching forms comes from the change of the AdaLN gates between the anchor and skip steps. Module-level caching preserves these module-wise gate variations but requires storing individual module features, while residual caching stores only the aggregated residual and therefore loses this fine-grained information.

\vspace{-1mm}
\paragraph{Low-Rank Gate Decomposition.} We observe that AdaLN gate trajectories are low-rank across timesteps. We center the gate trajectories and apply a rank-$K$ truncated SVD:
\begin{equation}
G=\big[\,\mathbf{g}_\ell(t)-\bar{\mathbf{g}}_\ell\,\big]_{\ell,t}\approx U_K\Sigma_KV_K^{\top},
\qquad
\mathbf{g}_\ell(t)\approx\bar{\mathbf{g}}_\ell+\sum_{k=1}^{K}b_k(t)\,\mathbf{w}_{\ell k},
\label{eq:lowrank}
\end{equation}
where $\mathbf{w}_{\ell k}$ is the module-wise weight and $b_k(t)$ is the timestep-dependent basis. Therefore,
\begin{equation}
\mathbf{g}_\ell(t)-\mathbf{g}_\ell(a)\approx\sum_{k=1}^{K}\big[b_k(t)-b_k(a)\big]\,\mathbf{w}_{\ell k}.
\label{eq:gatediff}
\end{equation}

\vspace{-1mm}
\paragraph{Aggregated Cache Construction.} Substituting Equation~\ref{eq:gatediff} into Equation~\ref{eq:diff} allows the module features to be aggregated into one residual feature cache and $K$ aggregated feature caches:
\begin{equation}
\mathbf{C}_{\mathrm{res}}(a)=\sum_{\ell}\mathbf{g}_\ell(a)\odot\mathbf{f}_\ell(a),
\qquad
\mathbf{C}_k(a)=\sum_{\ell}\mathbf{w}_{\ell k}\odot\mathbf{f}_\ell(a).
\label{eq:blobs}
\end{equation}
Since $\hat{\mathbf{r}}_{\mathrm{R}}(t)=P_t\big[\mathbf{C}_{\mathrm{res}}(a)\big]$, LiteCa predicts
\begin{equation}
\hat{\mathbf{r}}_{\mathrm{LiteCa}}(t)=\hat{\mathbf{r}}_{\mathrm{R}}(t)
+\sum_{k=1}^{K}P_t\Big[\big[b_k(t)-b_k(a)\big]\,\mathbf{C}_k(a)\Big]
\;\approx\;\hat{\mathbf{r}}_{\mathrm{M}}(t).
\label{eq:recombine}
\end{equation}
LiteCa therefore replaces $L$ module-level caches with only $K+1$ caches per history node. When $K=0$, LiteCa corresponds to residual caching, while increasing $K$ provides a closer approximation to module-level caching.

\vspace{-1mm}
\subsubsection{Test-Time Correction}
\label{sec:ttc}
\vspace{-1mm}

Although the low-rank representation approximates module-level caching, a closer approximation does not necessarily lead to better generation quality. We therefore introduce \emph{Test-Time Correction} (TTC) to adjust the contribution of each aggregated feature component without changing the cached features or the original extrapolation rule.

Let the $k$-th aggregated correction component be
\begin{equation}
\mathbf{r}_k(t)=P_t\Big[\big[b_k(t)-b_k(a)\big]\,\mathbf{C}_k(a)\Big].
\label{eq:component}
\end{equation}
For each component, LiteCa introduces a correction coefficient $\lambda_k$. At a full-computation anchor $a$, the not-yet-updated history produces the counterfactual skip state $\hat{\mathbf{h}}(a;\boldsymbol{\lambda})$; with $\mathbf{h}_{\mathrm{F}}(a)$ the full-computation state and $J_a$ the readout Jacobian there, we solve
\begin{equation}
\hat{\boldsymbol{\lambda}}_a=\arg\min_{\boldsymbol{\lambda}}\Big\|J_a\big[\hat{\mathbf{h}}(a;\boldsymbol{\lambda})-\mathbf{h}_{\mathrm{F}}(a)\big]\Big\|_2^2.
\label{eq:calibmainnew}
\end{equation}
The coefficients are reused until the next anchor; Appendix~\ref{app:method} gives the full derivation and implementation details. The complete LiteCa prediction is
\begin{equation}
\boxed{\;\hat{\mathbf{r}}_{\mathrm{LiteCa}}(t;\boldsymbol{\lambda})=\hat{\mathbf{r}}_{\mathrm{R}}(t)+\sum_{k=1}^{K}\lambda_k\,\mathbf{r}_k(t)\;}
\label{eq:lambda}
\end{equation}
where $\lambda_k=0$ removes the corresponding aggregated component and $\lambda_k=1$ preserves its original low-rank contribution. The coefficients are not restricted to $[0,1]$, allowing LiteCa to go beyond a simple interpolation between residual caching and module-level caching.

\begin{table}[t]
\centering
\caption{\textbf{Quantitative comparison in text-to-image generation} on FLUX.1-dev and Qwen-Image-2512. Z-Image is reported in Table~\ref{tab:t2i-full}. Bold marks the lowest cache and latency in each host block.}
\label{tab:t2i}
\vspace{-1mm}
\setlength{\tabcolsep}{2.8pt}
\renewcommand{\arraystretch}{0.9}
{\scriptsize
\begin{tabular}{llccccccc}
\toprule
\multirow{2}{*}{Model} & \multirow{2}{*}{Method} & \multicolumn{4}{c}{Efficiency} & \multicolumn{3}{c}{Visual Retention} \\
\cmidrule(lr){3-6}\cmidrule(lr){7-9}
 & & Cache (GiB)$\downarrow$ & Reduction (\%)$\uparrow$ & Latency (s)$\downarrow$ & Speedup$\uparrow$ & PSNR$\uparrow$ & SSIM$\uparrow$ & LPIPS$\downarrow$ \\
\midrule
\multirow{5}{*}{FLUX.1-dev} & Full-step (100\% steps) & --- & --- & 16.305 & 1.00$\times$ & --- & --- & --- \\
\cmidrule(l){2-9}
 & TaylorSeer (FE=3, $N$=6, $O$=2) & 6.012 & --- & 4.263 & 3.83$\times$ & 16.0339 & 0.6501 & 0.3899 \\
 & \cellcolor{litecarow}LiteCa-TS (rank 1) & \cellcolor{litecarow}\textbf{0.141} & \cellcolor{litecarow}97.66 & \cellcolor{litecarow}\textbf{3.345} & \cellcolor{litecarow}4.88$\times$ & \cellcolor{litecarow}\textbf{16.9191} & \cellcolor{litecarow}\textbf{0.6797} & \cellcolor{litecarow}\textbf{0.3625} \\
\cmidrule(l){2-9}
 & HiCache (FE=3, $N$=6, $O$=2) & 6.012 & --- & 4.277 & 3.81$\times$ & 16.8502 & 0.6773 & \textbf{0.3479} \\
 & \cellcolor{litecarow}LiteCa-Hi (rank 1) & \cellcolor{litecarow}\textbf{0.141} & \cellcolor{litecarow}97.66 & \cellcolor{litecarow}\textbf{3.343} & \cellcolor{litecarow}4.88$\times$ & \cellcolor{litecarow}\textbf{17.2545} & \cellcolor{litecarow}\textbf{0.6917} & \cellcolor{litecarow}0.3544 \\
\midrule
\multirow{5}{*}{\shortstack[c]{Qwen-Image\\2512}} & Full-step (100\% steps) & --- & --- & 31.526 & 1.00$\times$ & --- & --- & --- \\
\cmidrule(l){2-9}
 & TaylorSeer (FE=5, $N$=6, $O$=2) & 16.926 & --- & 11.566 & 2.73$\times$ & 14.655 & 0.556 & 0.424 \\
 & \cellcolor{litecarow}LiteCa-TS (rank 2) & \cellcolor{litecarow}\rev{\textbf{0.422}} & \cellcolor{litecarow}\rev{97.51} & \cellcolor{litecarow}\textbf{10.039} & \cellcolor{litecarow}3.14$\times$ & \cellcolor{litecarow}\textbf{18.194} & \cellcolor{litecarow}\textbf{0.694} & \cellcolor{litecarow}\textbf{0.282} \\
\cmidrule(l){2-9}
 & HiCache (FE=5, $N$=6, $O$=2) & 16.926 & --- & 12.959 & 2.43$\times$ & 18.063 & 0.650 & 0.284 \\
 & \cellcolor{litecarow}LiteCa-Hi (rank 1) & \cellcolor{litecarow}\rev{\textbf{0.281}} & \cellcolor{litecarow}\rev{98.34} & \cellcolor{litecarow}\textbf{9.892} & \cellcolor{litecarow}3.19$\times$ & \cellcolor{litecarow}\textbf{20.017} & \cellcolor{litecarow}\textbf{0.753} & \cellcolor{litecarow}\textbf{0.249} \\
\bottomrule
\end{tabular}}

\vspace{1.5em}

\caption{\textbf{Quantitative comparison in text-to-video generation} on HunyuanVideo, Wan2.1 and MiniMax-H3. Bold marks the lowest cache and latency in each host block.}
\label{tab:t2v}
\vspace{-1mm}
\setlength{\tabcolsep}{2.8pt}
\renewcommand{\arraystretch}{0.9}
{\scriptsize
\begin{tabular}{llccccccc}
\toprule
\multirow{2}{*}{Model} & \multirow{2}{*}{Method} & \multicolumn{4}{c}{Efficiency} & \multicolumn{3}{c}{Visual Retention} \\
\cmidrule(lr){3-6}\cmidrule(lr){7-9}
 & & Cache (GiB)$\downarrow$ & Reduction (\%)$\uparrow$ & Latency (s)$\downarrow$ & Speedup$\uparrow$ & PSNR$\uparrow$ & SSIM$\uparrow$ & LPIPS$\downarrow$ \\
\midrule
\multirow{5}{*}{HunyuanVideo} & Full-step (100\% steps) & --- & --- & 134.023 & 1.00$\times$ & --- & --- & --- \\
\cmidrule(l){2-9}
 & TaylorSeer (FE=5, $N$=5, $O$=1) & 28.367 & --- & 42.987 & 3.12$\times$ & 20.9992 & 0.7440 & 0.2187 \\
 & \cellcolor{litecarow}LiteCa-TS (rank 3) & \cellcolor{litecarow}\textbf{0.934} & \cellcolor{litecarow}96.71 & \cellcolor{litecarow}\textbf{39.023} & \cellcolor{litecarow}3.43$\times$ & \cellcolor{litecarow}\textbf{22.4468} & \cellcolor{litecarow}\textbf{0.7807} & \cellcolor{litecarow}\textbf{0.1907} \\
\cmidrule(l){2-9}
 & HiCache (FE=5, $N$=5, $O$=1) & 28.367 & --- & 41.736 & 3.21$\times$ & 22.1183 & 0.7633 & 0.1969 \\
 & \cellcolor{litecarow}LiteCa-Hi (rank 3) & \cellcolor{litecarow}\textbf{0.934} & \cellcolor{litecarow}96.71 & \cellcolor{litecarow}\textbf{39.019} & \cellcolor{litecarow}3.43$\times$ & \cellcolor{litecarow}\textbf{22.9715} & \cellcolor{litecarow}\textbf{0.7876} & \cellcolor{litecarow}\textbf{0.1923} \\
\midrule
\multirow{5}{*}{Wan2.1} & Full-step (100\% steps) & --- & --- & 131.113 & 1.00$\times$ & --- & --- & --- \\
\cmidrule(l){2-9}
 & TaylorSeer (FE=8, $N$=5, $O$=1) & 33.742 & --- & 43.620 & 3.01$\times$ & 21.9269 & 0.8083 & 0.1332 \\
 & \cellcolor{litecarow}LiteCa-TS (rank 1) & \cellcolor{litecarow}\textbf{1.500} & \cellcolor{litecarow}95.56 & \cellcolor{litecarow}\textbf{42.687} & \cellcolor{litecarow}3.07$\times$ & \cellcolor{litecarow}\textbf{21.9881} & \cellcolor{litecarow}\textbf{0.8121} & \cellcolor{litecarow}\textbf{0.1319} \\
\cmidrule(l){2-9}
 & HiCache (FE=8, $N$=5, $O$=1) & 33.742 & --- & 46.066 & 2.85$\times$ & 23.7717 & 0.8381 & \textbf{0.1057} \\
 & \cellcolor{litecarow}LiteCa-Hi (rank 0) & \cellcolor{litecarow}\textbf{0.750} & \cellcolor{litecarow}97.78 & \cellcolor{litecarow}\textbf{42.369} & \cellcolor{litecarow}3.09$\times$ & \cellcolor{litecarow}\textbf{23.8067} & \cellcolor{litecarow}\textbf{0.8437} & \cellcolor{litecarow}0.1076 \\
\midrule
\multirow{5}{*}{MiniMax-H3} & Full-step (100\% steps) & --- & --- & 123.70 & 1.00$\times$ & --- & --- & --- \\
\cmidrule(l){2-9}
 & TaylorSeer (FE=8, $N$=5, $O$=1) & 19.560 & --- & 45.05 & 2.75$\times$ & 19.522 & 0.6428 & 0.2453 \\
 & \cellcolor{litecarow}LiteCa-TS (rank 3) & \cellcolor{litecarow}\textbf{0.782} & \cellcolor{litecarow}96.00 & \cellcolor{litecarow}\textbf{41.91} & \cellcolor{litecarow}2.95$\times$ & \cellcolor{litecarow}\textbf{20.230} & \cellcolor{litecarow}\textbf{0.6586} & \cellcolor{litecarow}\textbf{0.2371} \\
\cmidrule(l){2-9}
 & HiCache (FE=8, $N$=5, $O$=1) & 19.560 & --- & 43.32 & 2.86$\times$ & 20.334 & 0.6635 & 0.2245 \\
 & \cellcolor{litecarow}LiteCa-Hi (rank 1) & \cellcolor{litecarow}\textbf{0.391} & \cellcolor{litecarow}98.00 & \cellcolor{litecarow}\textbf{40.97} & \cellcolor{litecarow}3.02$\times$ & \cellcolor{litecarow}\textbf{20.872} & \cellcolor{litecarow}\textbf{0.6758} & \cellcolor{litecarow}\textbf{0.2227} \\
\bottomrule
\end{tabular}}
\end{table}

\begin{table}[t]
\centering
\caption{\textbf{Comparison with existing memory-efficient caching methods} on FLUX.1-dev over DrawBench-200. Full calls is the average number of fully computed steps, and cache includes the gate basis. Bold and underline mark the best and second-best cache and quality results within each family, and latency results within each paired run. CG-Taylor and FreqCa timings were collected separately from the other rows, so latency is compared only within paired runs.}
\label{tab:extensions}
\setlength{\tabcolsep}{4pt}
\renewcommand{\arraystretch}{0.9}
{\scriptsize
\begin{tabular}{llcccccc}
\toprule
\multirow{2}{*}{Family} & \multirow{2}{*}{Method} & \multicolumn{3}{c}{Efficiency} & \multicolumn{3}{c}{Visual Retention} \\
\cmidrule(lr){3-5}\cmidrule(lr){6-8}
 & & Full calls$\downarrow$ & Cache (GiB)$\downarrow$ & Latency (s)$\downarrow$ & PSNR$\uparrow$ & SSIM$\uparrow$ & LPIPS$\downarrow$ \\
\midrule
--- & Full-step (100\% steps) & 50.000 & --- & 16.305 & --- & --- & --- \\
\midrule
\multirow{4}{*}{Taylor} & TaylorSeer (FE=3, $N$=6, $O$=2) & 10.000 & 6.012 & \underline{4.263} & 16.0339 & 0.6501 & 0.3899 \\
 & \cellcolor{litecarow}+ LiteCa (rank 1) & \cellcolor{litecarow}10.000 & \cellcolor{litecarow}\underline{0.141} & \cellcolor{litecarow}\textbf{3.345} & \cellcolor{litecarow}16.9191 & \cellcolor{litecarow}\underline{0.6797} & \cellcolor{litecarow}\underline{0.3625} \\
 & CG-Taylor ($\tau$=0.30) & 10.225 & \textbf{0.094} & \underline{4.078} & \underline{17.5287} & 0.6460 & 0.4228 \\
 & \cellcolor{litecarow}+ LiteCa (rank 1) & \cellcolor{litecarow}10.145 & \cellcolor{litecarow}0.142 & \cellcolor{litecarow}\textbf{4.036} & \cellcolor{litecarow}\textbf{19.1485} & \cellcolor{litecarow}\textbf{0.7156} & \cellcolor{litecarow}\textbf{0.3329} \\
\midrule
\multirow{4}{*}{Hermite} & HiCache (FE=3, $N$=6, $O$=2) & 10.000 & 6.012 & \underline{4.277} & 16.8502 & 0.6773 & 0.3479 \\
 & \cellcolor{litecarow}+ LiteCa (rank 1) & \cellcolor{litecarow}10.000 & \cellcolor{litecarow}\textbf{0.141} & \cellcolor{litecarow}\textbf{3.343} & \cellcolor{litecarow}\textbf{17.2545} & \cellcolor{litecarow}\textbf{0.6917} & \cellcolor{litecarow}0.3544 \\
 & FreqCa (own schedule) & 10.000 & \textbf{0.141} & \textbf{3.291} & 17.1586 & 0.6800 & \textbf{0.3469} \\
 & \cellcolor{litecarow}+ LiteCa (rank 1) & \cellcolor{litecarow}10.000 & \cellcolor{litecarow}\underline{0.282} & \cellcolor{litecarow}\underline{3.451} & \cellcolor{litecarow}\underline{17.2247} & \cellcolor{litecarow}\underline{0.6837} & \cellcolor{litecarow}\underline{0.3475} \\
\bottomrule
\end{tabular}}
\end{table}

\vspace{-1mm}
\section{Experiments}
\label{sec:experiments}

\vspace{-1mm}
\subsection{Experimental settings}
\label{sec:settings}

\vspace{-1mm}
\paragraph{Model Configurations.} We evaluate LiteCa across five state-of-the-art diffusion models spanning two representative generative tasks: text-to-image generation with FLUX.1-dev \citep{flux2024}, Qwen-Image-2512 \citep{wu2025qwen}, and text-to-video generation with HunyuanVideo \citep{kong2024hunyuanvideo}, Wan2.1 \citep{wan2025wan}, and MiniMax-H3 \citep{minimax2026h3}, demonstrating that LiteCa provides a general solution for reducing cache memory overhead and improving overall inference efficiency across different models and tasks. Benchmarks, resolutions, frame counts, seeds, metrics and hardware are listed in Appendix~\ref{app:config}; throughout, a cached run is compared against \emph{full-step inference}: the same model with every denoising step computed and no feature cache (the \textsc{Full-step} row of every table).

\vspace{-1mm}
\subsection{Experiment Results}
\label{sec:results}

\begin{figure}[t]
\centering
\includegraphics[width=\linewidth]{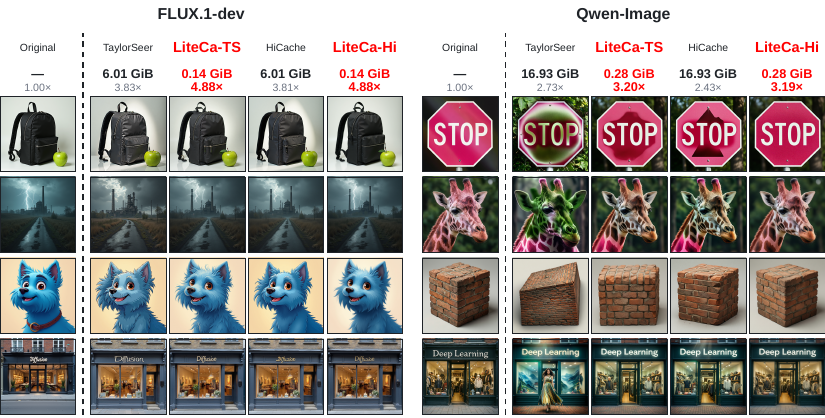}
\caption{\textbf{Qualitative comparison for text-to-image generation on DrawBench \citep{saharia2022photorealistic} prompts using FLUX.1-dev \citep{flux2024} and Qwen-Image \citep{wu2025qwen}.} FLUX.1-dev runs FE=3 and Qwen-Image FE=5, both with $N$=6 and $O$=2, and both LiteCa columns are rank 1. The two lines under each column are that setting's feature cache and its speedup over full-step inference, taken from Table~\ref{tab:t2i-full}.}
\label{fig:qual}
\end{figure}

\vspace{-1mm}
\paragraph{Text-to-Image Generation.}
\label{sec:t2i}
Table~\ref{tab:t2i} compares LiteCa with its two module-level hosts on two image models. Across the evaluated ranks, LiteCa reduces the persistent feature cache by $90.6$--$99.17\%$. The selected configurations improve PSNR and SSIM in all four model--host pairs, and LPIPS in three, while achieving $3.14$--$4.88\times$ speedup over full-step inference. Figure~\ref{fig:qual} shows the corresponding qualitative comparisons on FLUX.1-dev and Qwen-Image.

\begin{figure}[t]
\vspace{-2mm}
\centering
\includegraphics[width=\linewidth]{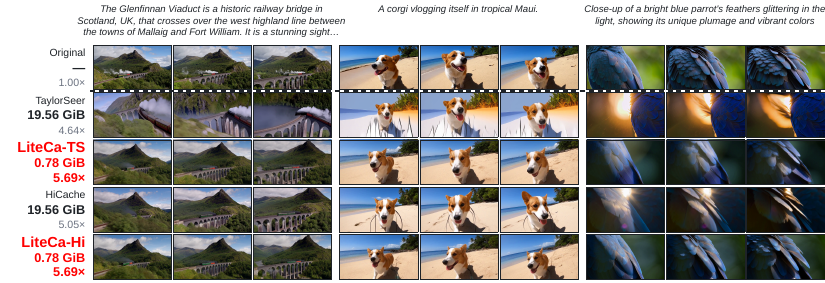}
\vspace{-6mm}
\caption{\textbf{Qualitative comparison for text-to-video generation on Movie Gen Video Bench \citep{polyak2024movie} prompts using MiniMax-H3 \citep{minimax2026h3}.} MiniMax-H3 runs FE=3, $N$=9 and $O$=1 with LiteCa at rank 3; the speedups shown are measured for this setting.}
\label{fig:qual-video}
\end{figure}

\vspace{-1mm}
\paragraph{Text-to-Video Generation.}
\label{sec:t2v}
Table~\ref{tab:t2v} extends the comparison to three video models. LiteCa reduces the feature cache by $91.1$--$99.2\%$ and is faster than both hosts on every model. It improves all three quality metrics on HunyuanVideo and MiniMax-H3; on Wan2.1 it improves PSNR and SSIM over both hosts and LPIPS over TaylorSeer. With HiCache on Wan2.1, rank 0 (residual caching) already matches module-level caching (Table~\ref{tab:t2v-full}). Figure~\ref{fig:qual-video} further shows that LiteCa remains visually closer to the full-step MiniMax-H3 output under an aggressive skip setting where the hosts degrade visibly.

\vspace{-1mm}
\subsection{Ablation study}
\label{sec:ablation}

\vspace{-1mm}
\paragraph{Comparison with Existing Memory-Efficient Methods.} We compare LiteCa with CG-Taylor~\citep{guan2025forecasting}, which improves efficiency by adapting the schedule for Taylor-based forecasting, and FreqCa~\citep{liu2025freqca}, which adopts frequency-aware Hermite forecasting. Unlike these methods, LiteCa compresses the cache representation without modifying the host schedule or predictor. When applied only to the original Taylor and Hermite hosts, LiteCa already achieves performance comparable to these specialized methods. To demonstrate LiteCa's plug-and-play capability, we further integrate it into both methods. Its TTC uses only a few additional low-rank cache components to improve performance while preserving the original schedule and predictor (Table~\ref{tab:extensions}). The complete rank sweep is reported in Appendix~\ref{app:extensions-full}.

\begin{figure}[t]
\centering
\includegraphics[width=\linewidth]{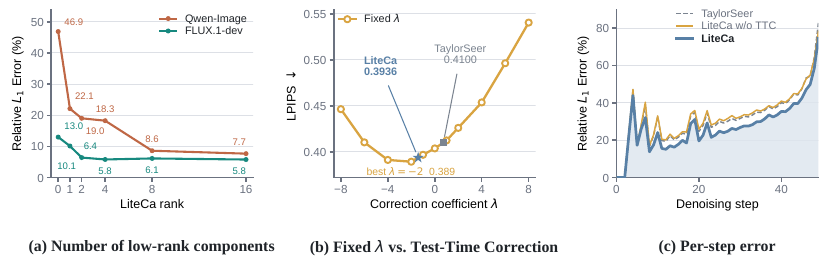}
\vspace{-6mm}
\caption{\textbf{Ablation studies.} (a) Final-latent relative $L_1$ error to module-level TaylorSeer versus LiteCa rank, with Test-Time Correction disabled, on FLUX.1-dev and Qwen-Image. (b) LPIPS against full-step FLUX.1-dev under fixed correction coefficients $\lambda$, with TaylorSeer and online Test-Time Correction shown as references. (c) Per-step relative $L_1$ output error on FLUX.1-dev for TaylorSeer and LiteCa with and without Test-Time Correction. LiteCa is at rank 1 in (b) and (c). Lower is better.}
\label{fig:rank-ablation}
\end{figure}

\vspace{-2mm}
\paragraph{Number of Low-Rank Components.} We disable Test-Time Correction and vary only the LiteCa rank. Figure~\ref{fig:rank-ablation}a shows that the error relative to module-level TaylorSeer falls rapidly with only a few components, confirming that the low-rank structure in Figure~\ref{fig:teaser}c persists during inference.

\vspace{-2mm}
\paragraph{Effect of the Correction Coefficient.} We observe that the best performance does not necessarily occur at a correction coefficient of 0 or 1. Here, $\lambda=0$ corresponds to residual caching, while $\lambda=1$ simply adds the low-rank component to approximate module-level caching. We therefore compare different fixed correction coefficients and find that the best setting can lie away from both endpoints (Figure~\ref{fig:rank-ablation}b). Test-Time Correction estimates the correction coefficient online without offline search or calibration. As shown in Figure~\ref{fig:rank-ablation}c, and per prompt in Figure~\ref{fig:ttcphase}, Test-Time Correction consistently reduces the prediction error at skipped steps.

\needspace{4\baselineskip}
\vspace{-1mm}
\subsection[Analysis]{\rev{Analysis}}
\label{sec:main-analysis}

\begin{figure}[!tb]
\centering
\begin{minipage}[b]{0.49\linewidth}
\centering
\includegraphics[width=\linewidth]{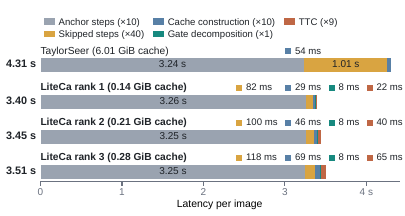}\\[2mm]
{\fontsize{7.6}{9}\selectfont\textbf{\rev{(a) Latency breakdown}}}
\end{minipage}\hfill
\begin{minipage}[b]{0.49\linewidth}
\centering
\includegraphics[width=\linewidth]{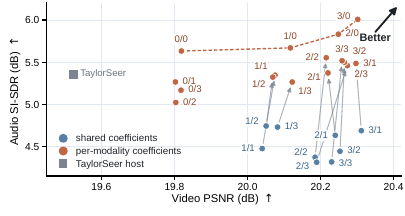}\\[2mm]
{\fontsize{7.6}{9}\selectfont\textbf{\rev{(b) Ranks and coefficients per modality}}}
\end{minipage}
\caption{\rev{\textbf{Latency and per-modality ranks.} (a) Per-image latency on FLUX.1-dev (FE=3, $N$=6, $O$=2), divided into non-overlapping components; $\times n$ denotes the execution count. (b) Mean video PSNR against mean audio SI-SDR, both relative to full-step inference, on MiniMax-H3 (128 prompts from Movie Gen Video Bench; Table~\ref{tab:stream-rank}). Points are labelled by video rank / audio rank. Blue denotes coefficients shared across modalities, and orange denotes coefficients fitted per modality; the dashed line connects the settings without audio components.}}
\label{fig:latency-breakdown}
\label{fig:stream-beta}
\end{figure}

\vspace{-1mm}
\paragraph{\rev{Latency Breakdown.}} \rev{Figure~\ref{fig:latency-breakdown}a accounts separately for cache construction, the gate decomposition, and Test-Time Correction. These three components add little to the latency of a forward pass, so each of them can be computed online. With all three included, LiteCa is still faster than the host at every rank, because a skipped step forecasts only $K+1$ aggregated caches rather than one expansion for every module.}

\vspace{-2mm}
\paragraph{\rev{Ranks for Different Streams and Modalities.}} \rev{Each residual stream, and each modality with its own AdaLN modulation, has its own gate trajectory (Figure~\ref{fig:streamrank}), so LiteCa can set the rank and fit the Test-Time Correction coefficients separately for each of them. On MiniMax-H3, a higher video rank improves the video. At the same ranks, replacing the coefficient shared across modalities with a coefficient for each modality substantially improves the audio (Figure~\ref{fig:stream-beta}b; App.~\ref{app:stream-rank}).}

\vspace{-2mm}
\paragraph{Further analysis.} \leavevmode\rev{The appendix covers low-rank analysis (App.~\ref{app:lowrank}), online rank pruning (App.~\ref{app:autorank}), Test-Time Correction and its linearization (App.~\ref{app:ttcanalysis}), memory (App.~\ref{app:analysis}), and reference-free quality (App.~\ref{app:quality}).}

\vspace{-2mm}
\section{Conclusion}
\label{sec:conclusion}
\vspace{-2mm}

\rev{We present LiteCa, a new training-free and plug-and-play framework for memory-efficient feature caching. It builds on our finding that AdaLN modulation parameters exhibit a strong low-rank structure. LiteCa unifies residual caching and module-level caching within a compact cache representation with an adjustable rank $K$ for different memory budgets. Test-Time Correction further estimates the contribution of the aggregated features at anchor steps. Across diverse image and video DiTs, LiteCa reduces feature-cache memory by \textbf{90--99\%} compared with module-level caching while improving generation quality and inference speed. \emph{Limitations and future work.} LiteCa currently requires a forecasting method that is linear in the cached features, and Test-Time Correction estimates the correction coefficients only at anchor steps. Extending LiteCa to nonlinear forecasting methods and developing more effective correction strategies would address these limitations. Beyond these, applying LiteCa to multi-stream and layer-wise caching is a promising direction.}




\bibliography{references}
\bibliographystyle{iclr2027_conference}

\clearpage
\appendix
\makeatletter
\setlength{\@fptop}{0pt}
\makeatother
\etocdepthtag.toc{appendix}
\etocsettagdepth{mainpaper}{none}
\etocsettagdepth{appendix}{subsection}
\renewcommand{\contentsname}{Appendix}
\tableofcontents
\clearpage

\section{Experimental Setup}
\label{app:config}

\paragraph{Evaluation protocol.} Following previous works \citep{chung2026seacache}, for text-to-image generation, we evaluate on 200 prompts from DrawBench \citep{saharia2022photorealistic} and generate images at a resolution of $1024\times1024$. For text-to-video generation, we use the 944 prompts from VBench \citep{huang2024vbench}. HunyuanVideo generates 65-frame videos at a resolution of $480\times640$, while Wan2.1 \rev{(T2V-1.3B)} generates 81-frame videos at $480\times832$. In addition, following \rev{the prompt selection of} \citet{yin2024causvid}, we evaluate \rev{MiniMax-H3} using the first 128 prompts from \rev{Movie Gen Video Bench} \citep{polyak2024movie} and generate 124-frame videos at a resolution of $672\times384$. For each experimental setting, we use the outputs of the original model with full timesteps as the reference and compute PSNR, LPIPS \citep{zhang2018lpips}, and SSIM between each cached sample and its corresponding reference, followed by averaging over all samples. We further measure the GPU memory occupied by the additional feature tensors stored for caching during inference and report it in \rev{GiB}. For the $i$-th prompt, we use a fixed seed of $\text{base seed}+i$, and use the same prompt-specific seed across all methods. All experiments run on NVIDIA Blackwell Pro 6000 GPUs.

\section{Additional method details}
\label{app:method}

\subsection{Formal assumptions}

\begin{assumption}[Precomputable Low-Rank AdaLN Parameters]
\label{ass:gate}
The AdaLN parameters $\{\boldsymbol{\gamma}_\ell(t),\boldsymbol{\beta}_\ell(t),\mathbf{g}_\ell(t)\}$ depend only on the timestep and conditioning known before sampling, allowing their full trajectories to be precomputed before denoising. We observe that the shift, scale and gate trajectories are all low-rank when stacked across modules and channels (Figure~\ref{fig:teaser}; Section~\ref{sec:ablation}); the LiteCa cache construction specifically uses a rank-$K$ approximation of the gate trajectory, with $K\ll\min(LC,T)$.
\end{assumption}

\begin{assumption}[Linear Temporal Extrapolation]
\label{ass:linear}
We consider extrapolators that form feature-independent scalar linear combinations of cached features. Thus, for any fixed $\mathbf{w}\in\mathbb{R}^{C}$ and any cached quantities $\mathbf{u}$ and $\mathbf{v}$,
\begin{equation}
\begin{aligned}
P_t\big[\{\mathbf{w}\odot\mathbf{u}(a_j)\}_j\big]&=\mathbf{w}\odot P_t\big[\{\mathbf{u}(a_j)\}_j\big],\\
P_t\big[\{\mathbf{u}(a_j)+\mathbf{v}(a_j)\}_j\big]&=P_t\big[\{\mathbf{u}(a_j)\}_j\big]+P_t\big[\{\mathbf{v}(a_j)\}_j\big].
\end{aligned}
\label{eq:linear}
\end{equation}
\end{assumption}

\subsection{Implementation and calibration details}

\paragraph{Online calibration.}
At a full-computation anchor \(a\), the not-yet-updated cache history produces the residual-caching state
\[
\mathbf{h}_{\mathrm{R1}}(a)
=
\mathbf{h}_{\mathrm{in}}(a)+\hat{\mathbf{r}}_{\mathrm{R}}(a)
\]
and the correction components \(\{\mathbf{r}_k(a)\}_{k=1}^{K}\), while the full forward pass produces \(\mathbf{h}_{\mathrm{F}}(a)\). The model's native readout is
\begin{equation}
\Phi_t(\mathbf{h})
=
\mathrm{Proj}_{\mathrm{out}}\!\left(\mathrm{Norm}_{\mathrm{out},t}(\mathbf{h})\right),
\qquad
J_a
=
\left.\frac{\partial\Phi_a(\mathbf{h})}{\partial\mathbf{h}}\right|_{\mathbf{h}=\mathbf{h}_{\mathrm{F}}(a)}.
\label{eq:readoutjvp}
\end{equation}
Directly fitting the coefficients through the nonlinear readout would require iterative nonlinear optimisation. We instead linearise \(\Phi_a\) once at the full state and analytically compute the required Jacobian--vector products, without evaluating the native readout separately for every perturbed hidden state. The resulting target and correction directions are
\begin{equation}
\mathbf{T}_a
=
J_a\!\left[\mathbf{h}_{\mathrm{F}}(a)-\mathbf{h}_{\mathrm{R1}}(a)\right],
\qquad
\mathbf{X}_{k,a}
=
J_a\mathbf{r}_k(a),
\label{eq:calibjvp}
\end{equation}
and estimate the correction coefficients by
\begin{equation}
\hat{\boldsymbol{\lambda}}_a
=
\arg\min_{\boldsymbol{\lambda}}
\left\|
\sum_{k=1}^{K}\lambda_k\mathbf{X}_{k,a}-\mathbf{T}_a
\right\|_2^2.
\label{eq:calibappendix}
\end{equation}
All coefficients are solved jointly within the fixed interval \([\lambda_{\min},\lambda_{\max}]\) to avoid unstable extreme values. The fit uses only the current full-computation anchor before its caches are added to the history, and therefore requires neither future targets nor additional denoising-network evaluations.

\paragraph{Application at skipped steps.}
With \(a\) the most recent calibrated anchor, a skipped step \(t\) reconstructs the hidden state and then applies the native readout:
\begin{equation}
\hat{\mathbf{h}}_t
=
\mathbf{h}_{\mathrm{R1}}(t)
+
\sum_{k=1}^{K}\hat{\lambda}_{a,k}\mathbf{r}_k(t),
\qquad
\hat{\mathbf{y}}_t
=
\Phi_t\!\left(\hat{\mathbf{h}}_t\right).
\label{eq:apply}
\end{equation}
The Jacobian approximation is used only to estimate the coefficients at full-computation anchors; generation always uses the native readout.

\paragraph{Residual streams.} \rev{For models with several residual streams or a separate AdaLN modulation per modality, all main experiments share one set of gate components and Test-Time Correction coefficients across them; Appendix~\ref{app:stream-rank} varies both per modality on MiniMax-H3.}

\begin{algorithm}[H]
\caption{LiteCa with Test-Time Correction for one denoising run.}
\label{alg:ttc}
\begin{algorithmic}[1]
\REQUIRE host schedule with anchor set \(\mathcal{A}\), rank \(K\), and coefficient bounds \([\lambda_{\min},\lambda_{\max}]\)
\STATE precompute \(\{\mathbf{g}_\ell(t)\}_{t=1}^{T}\); SVD of the centred gate matrix \(\rightarrow\{b_k(t)\},\{\mathbf{w}_{\ell k}\}\)
\FOR{\(t=1,\dots,T\)}
  \IF{\(t\in\mathcal{A}\)}
    \STATE construct \(\mathbf{h}_{\mathrm{R1}}(t)\) and \(\{\mathbf{r}_k(t)\}\) from the current cache history
    \STATE compute \(\mathbf{h}_{\mathrm{F}}(t)\) and aggregated caches \(\mathbf{C}_{\mathrm{res}}(t),\mathbf{C}_{1..K}(t)\)
    \STATE compute \(\mathbf{T}_t\) and \(\{\mathbf{X}_{k,t}\}\); update \(\hat{\boldsymbol{\lambda}}\)
    \STATE update the cache history; \(\mathbf{h}\leftarrow\mathbf{h}_{\mathrm{F}}(t)\)
  \ELSE
    \STATE \(\mathbf{h}\leftarrow\mathbf{h}_{\mathrm{R1}}(t)+\sum_k\hat{\lambda}_k\mathbf{r}_k(t)\)
  \ENDIF
  \STATE \(\mathbf{y}_t\leftarrow\Phi_t(\mathbf{h})\) \hfill native readout
\ENDFOR
\end{algorithmic}
\end{algorithm}

\section{Low-Rank Analysis}
\label{app:lowrank}

\subsection{Gate trajectories across models}

\begin{figure}[h]
\centering
\includegraphics[width=\linewidth]{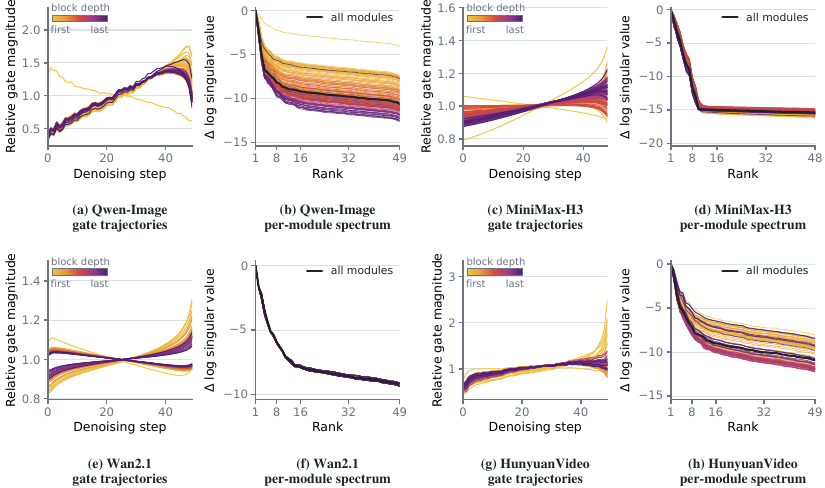}
\caption{\textbf{Gate trajectories and per-module singular spectra across models.} Each pair shows the module-normalized gate magnitude over denoising timesteps and the corresponding centered spectrum. Panels cover Qwen-Image, MiniMax-H3, Wan2.1, and HunyuanVideo; the pooled content-stream spectrum is shown in black.}
\label{fig:gatemotivation}
\end{figure}

Figure~\ref{fig:teaser}(a--c) analyzes the AdaLN modulation on FLUX.1-dev and Qwen-Image. We apply the same analysis to the remaining image and video architectures in Figure~\ref{fig:gatemotivation}. The singular spectra decay rapidly across models and modules: the gates change throughout sampling while remaining concentrated in a small temporal subspace, so temporal variation does not by itself imply a high-dimensional trajectory. \rev{Related analyses exist for smaller models. DiMR~\citep{liu2024dimr} finds that, in each block of a class-conditional DiT, the AdaLN scale and shift collected over the sampling steps are largely explained by two principal components. MTEO~\citep{cai2026mteo} finds the timestep embedding nearly two-dimensional across timesteps; since every module's modulation is computed from this embedding, a temporal structure shared across modules is plausible. The measurement here shows that in large text-to-image and text-to-video DiTs the gate trajectories of all modules and channels are nonetheless captured jointly by a few components.}

\begin{figure}[h]
\centering
\includegraphics[width=\linewidth]{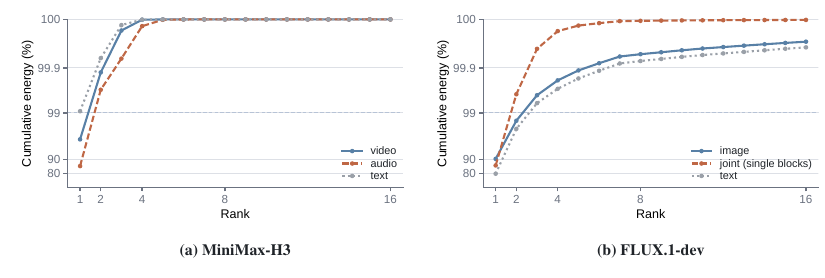}
\caption{\textbf{Gate spectrum for individual residual streams \rev{and modalities}.} \rev{(a) The text, video, and audio modalities of MiniMax-H3, each with its own AdaLN modulation.} (b) The image and text streams of FLUX.1-dev double blocks and its joint single blocks. The dashed line marks $99\%$ cumulative energy.}
\label{fig:streamrank}
\end{figure}

Different residual streams \rev{or modalities} need not have identical spectra. Figure~\ref{fig:streamrank} therefore measures each \rev{of them} independently. The differences are most visible at rank one, while a small number of components captures most of the gate variation in each. \rev{LiteCa also supports assigning different ranks to different modalities when needed (Appendix~\ref{app:stream-rank}).}

\subsection{Closed-loop rank analysis}
\label{app:rankladder}

Figure~\ref{fig:rank-ablation}a shows that a small rank is already effective during inference. Here, we extend this analysis to both TaylorSeer and HiCache and evaluate the complete denoising trajectory. This closed-loop setting captures the accumulation of approximation errors across skipped steps and therefore directly measures how closely LiteCa reproduces its module-level host.

\paragraph{Protocol.} We pair each LiteCa variant with the host from which it is constructed: LiteCa-TS with TaylorSeer and LiteCa-Hi with HiCache. All runs use closed-loop generation with Test-Time Correction disabled. Within each comparison, the seed, resolution, and anchor schedule are fixed, and only the rank is changed. We report the relative $L_1$ error of the final latent with respect to both the corresponding module-level host and full-step inference.

\begin{table}[h]
\centering
\caption{\textbf{Rank ladder on FLUX.1-dev.} Final-latent relative $L_1$ error over 11 prompts, to each LiteCa variant's own module-level host and to full-step inference; Test-Time Correction is disabled, so the rank is the only thing that changes down a column. The last row is the host by itself: a ladder converges \emph{towards} module-level caching when the second column of a pair approaches it. Bold marks the best value in each column; the two minima of a pair do not fall on the same rank.}
\label{tab:ladder-flux}
\setlength{\tabcolsep}{7pt}
\renewcommand{\arraystretch}{1.15}
\begin{tabular}{lcccc}
\toprule
\multirow{2}{*}{Rank} & \multicolumn{2}{c}{LiteCa-TS (host: TaylorSeer)} & \multicolumn{2}{c}{LiteCa-Hi (host: HiCache)} \\
\cmidrule(lr){2-3}\cmidrule(lr){4-5}
 & vs.\ host (\%) & vs.\ full step (\%) & vs.\ host (\%) & vs.\ full step (\%) \\
\midrule
0 & 12.99 & \textbf{38.28} & 12.98 & \textbf{35.27} \\
1 & 10.13 & 39.46 & 7.08 & 36.53 \\
2 & 6.41 & 39.95 & 5.03 & 37.20 \\
4 & 5.81 & 40.05 & 5.60 & 37.24 \\
8 & 6.14 & 39.95 & 4.83 & 37.23 \\
16 & \textbf{5.79} & 39.86 & \textbf{4.63} & 37.24 \\
\midrule
\textit{host alone} & --- & 39.88 & --- & 37.27 \\
\bottomrule
\end{tabular}
\end{table}

\begin{table}[h]
\centering
\caption{\textbf{Rank ladder on Qwen-Image.} Final-latent relative $L_1$ error over 11 prompts, to each LiteCa variant's own module-level host and to full-step inference; Test-Time Correction is disabled, so the rank is the only thing that changes down a column. The last row is the host by itself: a ladder converges \emph{towards} module-level caching when the second column of a pair approaches it. Bold marks the best value in each column; the two minima of a pair do not fall on the same rank.}
\label{tab:ladder-qwen}
\setlength{\tabcolsep}{7pt}
\renewcommand{\arraystretch}{1.15}
\begin{tabular}{lcccc}
\toprule
\multirow{2}{*}{Rank} & \multicolumn{2}{c}{LiteCa-TS (host: TaylorSeer)} & \multicolumn{2}{c}{LiteCa-Hi (host: HiCache)} \\
\cmidrule(lr){2-3}\cmidrule(lr){4-5}
 & vs.\ host (\%) & vs.\ full step (\%) & vs.\ host (\%) & vs.\ full step (\%) \\
\midrule
0 & 46.87 & 88.43 & 23.91 & 44.80 \\
1 & 22.12 & 59.25 & 11.90 & 33.16 \\
2 & 19.02 & \textbf{52.22} & 7.02 & \textbf{33.05} \\
4 & 18.26 & 64.48 & 7.22 & 36.20 \\
8 & 8.61 & 59.31 & 4.87 & 35.12 \\
16 & \textbf{7.67} & 58.38 & \textbf{4.38} & 34.72 \\
\midrule
\textit{host alone} & --- & 58.51 & --- & 34.82 \\
\bottomrule
\end{tabular}
\end{table}

\begin{figure}[h]
\centering
\includegraphics[width=\linewidth]{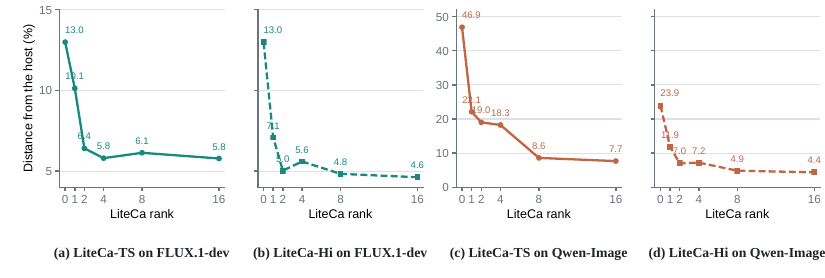}
\caption{\textbf{Closed-loop rank ladders.} Final-latent relative $L_1$ error to each LiteCa variant's module-level host, with Test-Time Correction disabled.}
\label{fig:rankladder}
\end{figure}

\paragraph{Results.} As shown in Tables~\ref{tab:ladder-flux} and~\ref{tab:ladder-qwen} and Figure~\ref{fig:rankladder}, FLUX.1-dev approaches both hosts rapidly: increasing the rank from zero to two reduces the host error from $13.0\%$ to $6.4\%$ for TaylorSeer and to $5.0\%$ for HiCache, with little additional improvement at higher ranks. Qwen-Image exhibits a stronger host-dependent trend. LiteCa-Hi again reaches a low error at rank two ($7.0\%$), whereas LiteCa-TS continues to improve and reaches a single-digit error at rank eight. These results show that a small number of components captures most of the module-level behavior, while the most suitable rank can depend on both the model and the underlying caching method. This supports using rank as a simple memory--accuracy control rather than fixing one value for every setting. Closeness to the host is not the same as closeness to full-step inference: on FLUX.1-dev the smallest distance to full-step inference is reached at rank zero, before any gate component is added, and raising the rank moves each arm towards the host's own distance rather than below it; on Qwen-Image the two minima again fall on different ranks. The second column of each pair is therefore a convergence check on module-level caching, not a quality ranking.

\FloatBarrier
\subsection[Different ranks and coefficients for different modalities]{\rev{Different ranks and coefficients for different modalities}}
\label{app:stream-rank}

\begin{table}[!h]
\centering
\caption{\rev{\textbf{Different ranks and coefficients for the video and audio modalities} on MiniMax-H3 (128 prompts from Movie Gen Video Bench, LiteCa-TS with Test-Time Correction).} \rev{Ranks are the numbers of gate components kept for the video and audio modalities; equal ranks with shared coefficients are the total-rank runs of Table~\ref{tab:t2v-full}.} \rev{Shared: one Test-Time Correction coefficient per component, shared by the modalities that hold it, as in all main experiments; per modality: one fit per modality.} \rev{When at most one modality holds components (video or audio rank 0), the two fits coincide (--).} \rev{Bold: in the upper block, the best value among the settings with a zero rank; in the lower block, the better of the two coefficient choices for the same cache, with ties not marked.} \rev{Cache is measured in these runs.}}
\label{tab:stream-rank}
\setlength{\tabcolsep}{4pt}
\renewcommand{\arraystretch}{1.12}
\resizebox{\linewidth}{!}{%
\revcolor
\begin{tabular}{llccccccc}
\toprule
 & & & \multicolumn{3}{c}{Video} & \multicolumn{3}{c}{Audio} \\
\cmidrule(lr){4-6}\cmidrule(lr){7-9}
\rev{Method (video / audio rank)} & \rev{Coefficients} & \rev{Cache (GiB)} & \rev{PSNR$\uparrow$} & \rev{SSIM$\uparrow$} & \rev{LPIPS$\downarrow$} & \rev{SI-SDR (dB)$\uparrow$} & \rev{log-mel L1$\downarrow$} & \rev{MR-STFT$\downarrow$} \\
\midrule
\rev{TaylorSeer (FE=8, $N$=5, $O$=1)} & \rev{--} & 19.581 & \rev{19.522} & \rev{0.6428} & \rev{0.2453} & \rev{5.36} & \rev{0.2052} & \rev{1.0118} \\
\midrule
\rev{LiteCa-TS, 0 / 0 (total rank 0)} & \rev{--} & \rev{\textbf{0.196}} & \rev{19.819} & \rev{0.6485} & \rev{0.2439} & \rev{5.63} & \rev{0.1976} & \rev{0.9593} \\
\rev{LiteCa-TS, 1 / 0} & \rev{--} & \rev{0.385} & \rev{20.117} & \rev{0.6564} & \rev{0.2390} & \rev{5.67} & \rev{0.1965} & \rev{0.9416} \\
\rev{LiteCa-TS, 2 / 0} & \rev{--} & \rev{0.572} & \rev{20.249} & \rev{0.6583} & \rev{0.2385} & \rev{5.83} & \rev{0.1955} & \rev{0.9430} \\
\rev{LiteCa-TS, 3 / 0} & \rev{--} & \rev{0.758} & \rev{\textbf{20.302}} & \rev{\textbf{0.6611}} & \rev{\textbf{0.2360}} & \rev{\textbf{6.01}} & \rev{\textbf{0.1935}} & \rev{\textbf{0.9296}} \\
\rev{LiteCa-TS, 0 / 1} & \rev{--} & \rev{0.206} & \rev{19.803} & \rev{0.6495} & \rev{0.2438} & \rev{5.27} & \rev{0.2054} & \rev{0.9850} \\
\rev{LiteCa-TS, 0 / 2} & \rev{--} & \rev{0.215} & \rev{19.804} & \rev{0.6484} & \rev{0.2437} & \rev{5.02} & \rev{0.2073} & \rev{1.0040} \\
\rev{LiteCa-TS, 0 / 3} & \rev{--} & \rev{0.223} & \rev{19.818} & \rev{0.6491} & \rev{0.2442} & \rev{5.17} & \rev{0.2063} & \rev{0.9933} \\
\midrule
\multirow{2}{*}{\rev{LiteCa-TS, 1 / 1 (total rank 1)}} & \rev{shared} & \rev{0.392} & \rev{20.040} & \rev{0.6544} & \rev{\textbf{0.2396}} & \rev{4.48} & \rev{0.2185} & \rev{1.0067} \\
 & \cellcolor{litecarow}\rev{per modality} & \cellcolor{litecarow}\rev{0.392} & \cellcolor{litecarow}\rev{\textbf{20.075}} & \cellcolor{litecarow}\rev{\textbf{0.6549}} & \cellcolor{litecarow}\rev{0.2399} & \cellcolor{litecarow}\rev{\textbf{5.35}} & \cellcolor{litecarow}\rev{\textbf{0.2035}} & \cellcolor{litecarow}\rev{\textbf{0.9634}} \\
\midrule
\multirow{2}{*}{\rev{LiteCa-TS, 1 / 2}} & \rev{shared} & \rev{0.401} & \rev{20.051} & \rev{0.6547} & \rev{\textbf{0.2399}} & \rev{4.74} & \rev{0.2154} & \rev{0.9880} \\
 & \cellcolor{litecarow}\rev{per modality} & \cellcolor{litecarow}\rev{0.401} & \cellcolor{litecarow}\rev{\textbf{20.069}} & \cellcolor{litecarow}\rev{\textbf{0.6553}} & \cellcolor{litecarow}\rev{0.2404} & \cellcolor{litecarow}\rev{\textbf{5.32}} & \cellcolor{litecarow}\rev{\textbf{0.2033}} & \cellcolor{litecarow}\rev{\textbf{0.9641}} \\
\midrule
\multirow{2}{*}{\rev{LiteCa-TS, 1 / 3}} & \rev{shared} & \rev{0.410} & \rev{20.082} & \rev{\textbf{0.6566}} & \rev{\textbf{0.2381}} & \rev{4.73} & \rev{0.2144} & \rev{0.9909} \\
 & \cellcolor{litecarow}\rev{per modality} & \cellcolor{litecarow}\rev{0.410} & \cellcolor{litecarow}\rev{\textbf{20.122}} & \cellcolor{litecarow}\rev{0.6551} & \cellcolor{litecarow}\rev{0.2397} & \cellcolor{litecarow}\rev{\textbf{5.27}} & \cellcolor{litecarow}\rev{\textbf{0.2038}} & \cellcolor{litecarow}\rev{\textbf{0.9636}} \\
\midrule
\multirow{2}{*}{\rev{LiteCa-TS, 2 / 1}} & \rev{shared} & \rev{0.580} & \rev{\textbf{20.240}} & \rev{0.6579} & \rev{0.2386} & \rev{4.63} & \rev{0.2155} & \rev{0.9947} \\
 & \cellcolor{litecarow}\rev{per modality} & \cellcolor{litecarow}\rev{0.580} & \cellcolor{litecarow}\rev{20.220} & \cellcolor{litecarow}\rev{\textbf{0.6588}} & \cellcolor{litecarow}\rev{0.2386} & \cellcolor{litecarow}\rev{\textbf{5.37}} & \cellcolor{litecarow}\rev{\textbf{0.2011}} & \cellcolor{litecarow}\rev{\textbf{0.9647}} \\
\midrule
\multirow{2}{*}{\rev{LiteCa-TS, 2 / 2 (total rank 2)}} & \rev{shared} & \rev{0.587} & \rev{20.185} & \rev{\textbf{0.6583}} & \rev{\textbf{0.2376}} & \rev{4.37} & \rev{0.2218} & \rev{1.0171} \\
 & \cellcolor{litecarow}\rev{per modality} & \cellcolor{litecarow}\rev{0.588} & \cellcolor{litecarow}\rev{\textbf{20.216}} & \cellcolor{litecarow}\rev{0.6580} & \cellcolor{litecarow}\rev{0.2393} & \cellcolor{litecarow}\rev{\textbf{5.55}} & \cellcolor{litecarow}\rev{\textbf{0.1995}} & \cellcolor{litecarow}\rev{\textbf{0.9512}} \\
\midrule
\multirow{2}{*}{\rev{LiteCa-TS, 2 / 3}} & \rev{shared} & \rev{0.597} & \rev{20.189} & \rev{0.6586} & \rev{\textbf{0.2374}} & \rev{4.31} & \rev{0.2228} & \rev{1.0248} \\
 & \cellcolor{litecarow}\rev{per modality} & \cellcolor{litecarow}\rev{0.597} & \cellcolor{litecarow}\rev{\textbf{20.273}} & \cellcolor{litecarow}\rev{\textbf{0.6599}} & \cellcolor{litecarow}\rev{0.2378} & \cellcolor{litecarow}\rev{\textbf{5.46}} & \cellcolor{litecarow}\rev{\textbf{0.2020}} & \cellcolor{litecarow}\rev{\textbf{0.9511}} \\
\midrule
\multirow{2}{*}{\rev{LiteCa-TS, 3 / 1}} & \rev{shared} & \rev{0.767} & \rev{\textbf{20.312}} & \rev{\textbf{0.6611}} & \rev{\textbf{0.2352}} & \rev{4.69} & \rev{0.2143} & \rev{0.9924} \\
 & \cellcolor{litecarow}\rev{per modality} & \cellcolor{litecarow}\rev{0.767} & \cellcolor{litecarow}\rev{20.297} & \cellcolor{litecarow}\rev{0.6602} & \cellcolor{litecarow}\rev{0.2370} & \cellcolor{litecarow}\rev{\textbf{5.49}} & \cellcolor{litecarow}\rev{\textbf{0.2007}} & \cellcolor{litecarow}\rev{\textbf{0.9480}} \\
\midrule
\multirow{2}{*}{\rev{LiteCa-TS, 3 / 2}} & \rev{shared} & \rev{0.775} & \rev{20.253} & \rev{\textbf{0.6604}} & \rev{\textbf{0.2357}} & \rev{4.44} & \rev{0.2209} & \rev{1.0082} \\
 & \cellcolor{litecarow}\rev{per modality} & \cellcolor{litecarow}\rev{0.775} & \cellcolor{litecarow}\rev{\textbf{20.266}} & \cellcolor{litecarow}\rev{0.6595} & \cellcolor{litecarow}\rev{0.2375} & \cellcolor{litecarow}\rev{\textbf{5.50}} & \cellcolor{litecarow}\rev{\textbf{0.2004}} & \cellcolor{litecarow}\rev{\textbf{0.9551}} \\
\midrule
\multirow{2}{*}{\rev{LiteCa-TS, 3 / 3 (total rank 3)}} & \rev{shared} & \rev{0.783} & \rev{20.230} & \rev{0.6586} & \rev{\textbf{0.2371}} & \rev{4.32} & \rev{0.2235} & \rev{1.0228} \\
 & \cellcolor{litecarow}\rev{per modality} & \cellcolor{litecarow}\rev{0.783} & \cellcolor{litecarow}\rev{\textbf{20.259}} & \cellcolor{litecarow}\rev{\textbf{0.6595}} & \cellcolor{litecarow}\rev{0.2377} & \cellcolor{litecarow}\rev{\textbf{5.52}} & \cellcolor{litecarow}\rev{\textbf{0.2014}} & \cellcolor{litecarow}\rev{\textbf{0.9406}} \\
\bottomrule
\end{tabular}}
\end{table}

\rev{MiniMax-H3 applies a separate AdaLN modulation to each modality within a single token sequence~\citep{minimax2026h3}. We study the video and audio modalities along two axes: the number of gate components kept per modality (the leading components of the shared basis), and whether the Test-Time Correction coefficients are shared across modalities or fitted per modality. Table~\ref{tab:stream-rank} covers all combinations of 0--3 video and 0--3 audio components and reports video fidelity together with three audio metrics against the full-step audio: scale-invariant SDR (SI-SDR), log-mel L1 distance, and multi-resolution STFT distance (MR-STFT).}

\rev{\emph{Shared coefficients degrade the audio.} With shared coefficients, audio SI-SDR falls below the host (4.31--4.74~dB vs.\ 5.36~dB). On the same cache, per-modality coefficients raise SI-SDR by 0.54--1.20~dB in all nine settings where both modalities hold components, while video PSNR changes by only $-0.02$ to $+0.08$~dB (Figure~\ref{fig:stream-beta}b).}

\rev{\emph{Only video gate components are beneficial.} Without audio components, video PSNR increases from 19.82 to 20.30~dB as the video rank grows from 0 to 3. In contrast, the audio shows no gain from its own gate components.}

\rev{These results favor per-modality coefficients and allocating gate components to the modalities that benefit from them. A principled cross-modality allocation rule remains future work.}

\FloatBarrier
\subsection{Online rank pruning}
\label{app:autorank}

Online rank pruning adapts LiteCa's active rank to each sample during denoising. It uses full outputs already computed at anchor steps to identify unreliable correction components, without an offline rank sweep for each sample.

\paragraph{Motivation.}
On DrawBench-200 with TaylorSeer, the first component's TTC coefficient retains its sign across consecutive anchors more often than those of the second and third components (Table~\ref{tab:autorank-sign}). This motivates pruning correction components that become unreliable as denoising proceeds.

\begin{table}[!ht]
\centering
\caption{\textbf{TTC coefficient sign stability across consecutive anchors.} The entries report the fraction of consecutive anchor pairs with matching coefficient signs for each gate component. We use TaylorSeer on DrawBench-200.}
\label{tab:autorank-sign}
\small
\begin{tabular}{lccc}
\toprule
Model & Component 1 & Component 2 & Component 3 \\
\midrule
FLUX.1-dev & 100\% & 83\% & 71\% \\
Qwen-Image & 71\% & 45\% & 37\% \\
\bottomrule
\end{tabular}
\end{table}

\paragraph{Pruning at anchors.}
At an anchor, we use the TTC coefficients from the previous anchor to check the cached prediction against the current full output. We prune components that no longer provide a reliable correction. We then refit TTC at the current anchor and apply the correction from the retained components over the next skipped interval.

\Needspace{17\baselineskip}
\paragraph{Evaluation.}
We evaluate online rank pruning on DrawBench-200 using the settings in Table~\ref{tab:t2i} for FLUX.1-dev and Qwen-Image-2512 with TaylorSeer and HiCache. We use $K_{\max}=3$, matching the cache-memory budget of fixed rank~3. In all four model--host settings, pruning yields higher mean PSNR and SSIM and lower mean LPIPS than fixed rank~3 (Table~\ref{tab:autorank-quality}).

\begin{table}[!ht]
\centering
\caption{\textbf{Image fidelity with online rank pruning on DrawBench-200.} Entries are PSNR$\uparrow$ / SSIM$\uparrow$ / LPIPS$\downarrow$ against full-step inference. Online pruning and fixed rank~3 use the same cache budget. Bold and underline mark the best and second-best scores per row and metric.}
\label{tab:autorank-quality}
\setlength{\tabcolsep}{3pt}
\renewcommand{\arraystretch}{1.16}
{\scriptsize
\begin{tabular}{llccc}
\toprule
Model & Host & \textbf{Online rank pruning} & Fixed rank 3 & Original host \\
\midrule
\multirow{2}{*}{FLUX.1-dev}
 & TaylorSeer & \cellcolor{litecarow}\textbf{16.948} / \textbf{.6795} / \textbf{.3640} & \underline{16.877} / \underline{.6714} / \underline{.3660} & 16.034 / .6501 / .3899 \\
 & HiCache & \cellcolor{litecarow}\textbf{17.135} / \textbf{.6880} / \underline{.3550} & \underline{17.093} / \underline{.6807} / .3578 & 16.850 / .6773 / \textbf{.3479} \\
\midrule
\multirow{2}{*}{Qwen-Image}
 & TaylorSeer & \cellcolor{litecarow}\textbf{18.281} / \textbf{.7196} / \textbf{.2722} & \underline{18.160} / \underline{.7011} / \underline{.2810} & 14.655 / .5559 / .4237 \\
 & HiCache & \cellcolor{litecarow}\textbf{19.962} / \textbf{.7366} / \textbf{.2462} & \underline{19.961} / \underline{.7328} / \underline{.2544} & 18.063 / .6500 / .2842 \\
\bottomrule
\end{tabular}}
\end{table}

\begin{figure}[!ht]
\centering
\includegraphics[width=\linewidth]{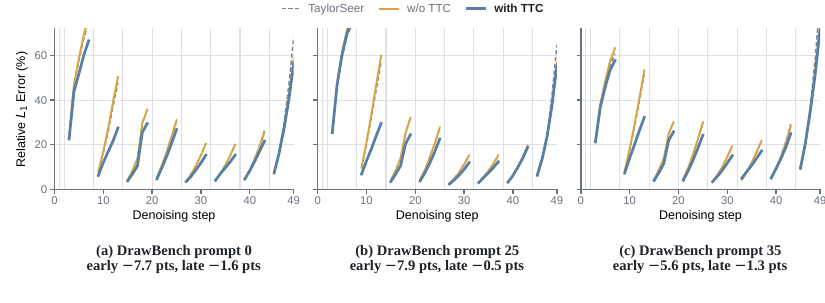}
\caption{\textbf{Teacher-forced per-step error, one panel for each prompt.} We evaluate LiteCa Rank $=1$ on FLUX.1-dev with FE$=3$, $N{=}6$ and $O{=}2$. The light vertical lines show the full-computation anchors, which have no error under teacher forcing and are not included in the comparison. The panels show the first three DrawBench category prompts, not selected examples. Within each anchor interval, the error increases as the step moves farther from the anchor. The gap between the two LiteCa settings also becomes larger, especially in the early and middle intervals. Without Test-Time Correction, LiteCa Rank $=1$ closely follows module-level TaylorSeer because the low-rank component only restores the module-level gates. The two curves almost overlap, with the gray dashed line under the orange curve. The gap between the two LiteCa curves therefore shows the improvement from Test-Time Correction.}
\label{fig:ttcphase}
\end{figure}

\paragraph{Rank across denoising stages.}
Table~\ref{tab:autorank-stages} shows that fewer components remain active near the end of denoising in all four settings. On FLUX.1-dev, this is consistent with residual caching becoming more competitive late in the trajectory (Figure~\ref{fig:teaser}d) and with the larger error reductions from TTC during the early and middle intervals (Figures~\ref{fig:rank-ablation}c and~\ref{fig:ttcphase}).

\begin{table}[!ht]
\centering
\caption{\textbf{Mean active rank over denoising on DrawBench-200.} All runs start at rank~3.}
\label{tab:autorank-stages}
\small
\begin{tabular}{llcccc}
\toprule
Model & Host & Steps 0--16 & Steps 17--33 & Steps 34--49 & Overall mean \\
\midrule
\multirow{2}{*}{FLUX.1-dev} & TaylorSeer & 2.52 & 1.67 & 0.91 & 1.66 \\
 & HiCache & 1.91 & 0.68 & 0.25 & 0.90 \\
\midrule
\multirow{2}{*}{Qwen-Image} & TaylorSeer & 2.44 & 0.29 & 0.00 & 0.76 \\
 & HiCache & 2.23 & 0.24 & 0.00 & 0.68 \\
\bottomrule
\end{tabular}
\end{table}

\FloatBarrier
\section{Test-Time Correction Analysis}
\label{app:ttcanalysis}

\subsection{Fixed-$\lambda$ sweep}

\begin{figure}[p]
\centering
\includegraphics[width=\textwidth,height=0.86\textheight,keepaspectratio]{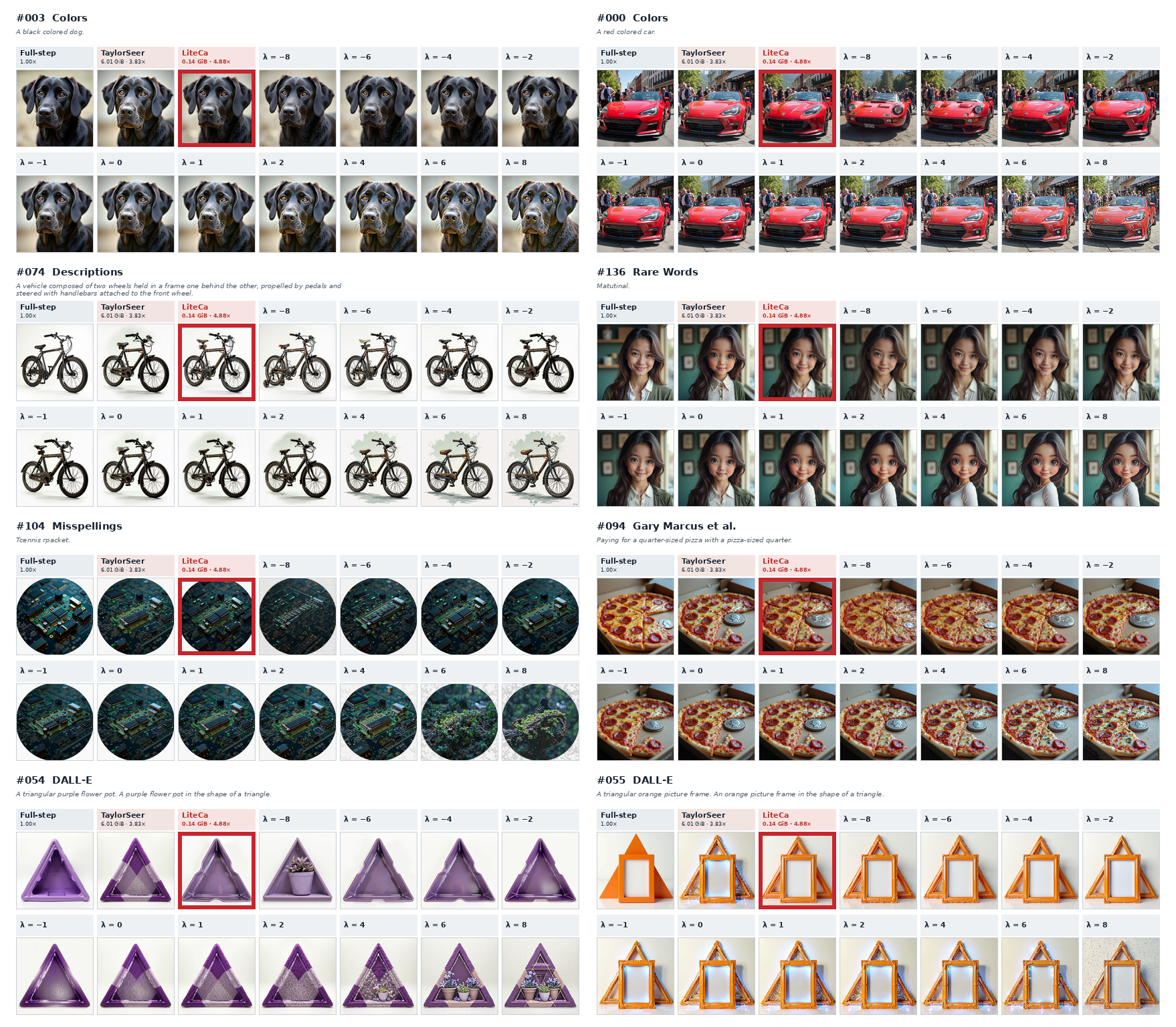}
\caption{\textbf{Fixed correction-coefficient sweep on FLUX.1-dev.} Eight diagnostic prompts are arranged in two columns to keep the full comparison on one page. Each prompt shows the full-step reference, TaylorSeer, LiteCa, and all eleven fixed $\lambda$ values under the same seed and FE$=3$, $N=6$, $O=2$ anchor schedule. The thick red keyline identifies LiteCa. \rev{Efficiency annotations follow Table~\ref{tab:t2i}: TaylorSeer uses 6.01~GiB of persistent feature cache and runs at $3.83\times$ the full-step baseline, whereas LiteCa uses 0.14~GiB and runs at $4.88\times$.} \rev{Here $\lambda=0$ corresponds to residual caching and $\lambda=1$ approximates module-level caching (Section~\ref{sec:ttc}); LiteCa is at rank 1 with online Test-Time Correction.}}
\label{fig:fixedlambda}
\end{figure}

Figure~\ref{fig:fixedlambda} complements the aggregate correction-coefficient ablation in Figure~\ref{fig:rank-ablation}b with prompt-level outputs. It retains every fixed coefficient evaluated in the DrawBench-55 sweep, together with the full-step reference, the TaylorSeer host and LiteCa with online Test-Time Correction. These examples are diagnostic views of the sweep rather than the basis for the aggregate conclusion, which is computed over all 55 prompts.

\FloatBarrier
\subsection{Teacher-forced per-step analysis}
\label{app:ttcphase}

Figure~\ref{fig:rank-ablation}c shows the per-step error of an ordinary generation, in which every step starts from the latent the previous step produced. That measurement cannot localise the gain: an improvement at an early step is carried into the latent of every later step, so a lower curve at step 40 may be entirely inherited from step 10. To ask where the gain is actually produced, we repeat it \emph{teacher-forced} --- at every step the latent is replaced by full-step inference's, so each step is evaluated from the same state for all arms and the errors cannot compound.

\paragraph{Results.} On FLUX.1-dev the gain is not uniform over the run: Test-Time Correction is most useful in the early and middle intervals.

\FloatBarrier
\subsection[Test-Time Correction across skipping intervals]{\rev{Test-Time Correction across skipping intervals}}
\label{app:ttc-interval}

\begin{figure}[h]
\centering
\includegraphics[width=\linewidth]{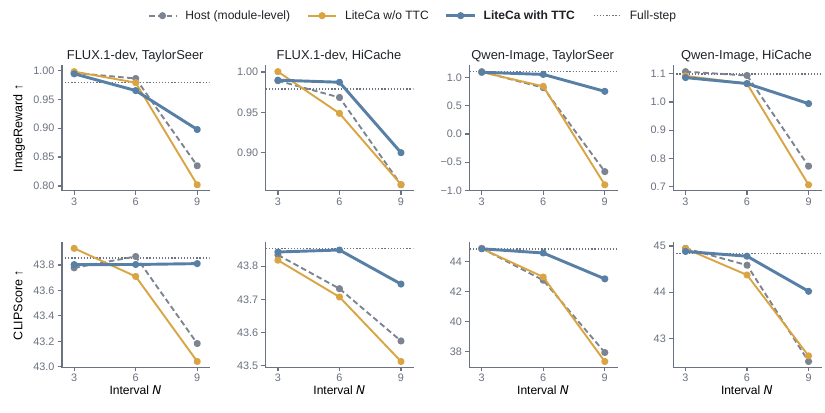}
\caption{\rev{\textbf{ImageReward and CLIPScore across skipping intervals} on DrawBench-200, for the module-level host, the rank-1 LiteCa cache without Test-Time Correction ($\lambda=1$) and LiteCa with Test-Time Correction (rank 1); the dotted line is the full-step model.}}
\label{fig:ttc-ir-clip}
\end{figure}

\rev{Table~\ref{tab:ttc-interval} compares each host, rank-1 LiteCa without Test-Time Correction ($\lambda=1$), and LiteCa with Test-Time Correction at $N=3$, 6 and 9.} \rev{Without Test-Time Correction, LiteCa stays within 0.4~dB PSNR of its host.} \rev{The PSNR gain of Test-Time Correction grows with the skipping interval, from $+0.30$ to $+1.47$~dB on FLUX.1-dev and from $+0.92$ to $+5.02$~dB on Qwen-Image with TaylorSeer.}
\rev{Figure~\ref{fig:ttc-ir-clip} shows ImageReward and CLIPScore for the same settings.} \rev{Without Test-Time Correction the rank-1 cache stays close to its host on both metrics; with it, LiteCa stays closest to the full-step model at $N=9$, where the host loses most.}

\begin{table}[h]
\centering
\caption{\rev{\textbf{Test-Time Correction across skipping intervals} on DrawBench-200, PSNR, SSIM and LPIPS against the full-step model. ``w/o TTC'' is the same rank-1 LiteCa cache with every coefficient fixed to $\lambda=1$.} \rev{The $N=6$ columns are the runs of Table~\ref{tab:t2i-full}.} \rev{Bold marks the best value in each host block.}}
\label{tab:ttc-interval}
\vspace{-1mm}
\setlength{\tabcolsep}{2.8pt}
\renewcommand{\arraystretch}{0.9}
\revcolor
{\scriptsize
\begin{tabular}{llccccccccc}
\toprule
\multirow{2}{*}{Model} & \multirow{2}{*}{Method} & \multicolumn{3}{c}{$N=3$} & \multicolumn{3}{c}{$N=6$} & \multicolumn{3}{c}{$N=9$} \\
\cmidrule(lr){3-5}\cmidrule(lr){6-8}\cmidrule(lr){9-11}
 & & PSNR$\uparrow$ & SSIM$\uparrow$ & LPIPS$\downarrow$ & PSNR$\uparrow$ & SSIM$\uparrow$ & LPIPS$\downarrow$ & PSNR$\uparrow$ & SSIM$\uparrow$ & LPIPS$\downarrow$ \\
\midrule
\multirow{6}{*}{FLUX.1-dev} & \rev{TaylorSeer (FE=3, $O$=2)} & \rev{19.77} & \rev{0.784} & \rev{0.217} & 16.03 & 0.650 & \rev{0.390} & \rev{14.45} & \rev{0.582} & \rev{0.502} \\
 & \rev{LiteCa-TS (rank 1, w/o TTC)} & \rev{19.76} & \rev{0.786} & \rev{0.217} & \rev{15.99} & \rev{0.654} & \rev{0.391} & \rev{14.34} & \rev{0.580} & \rev{0.513} \\
 & \cellcolor{litecarow}\rev{LiteCa-TS (rank 1)} & \cellcolor{litecarow}\rev{\textbf{20.06}} & \cellcolor{litecarow}\rev{\textbf{0.789}} & \cellcolor{litecarow}\rev{\textbf{0.213}} & \cellcolor{litecarow}\rev{\textbf{16.92}} & \cellcolor{litecarow}\rev{\textbf{0.680}} & \cellcolor{litecarow}\rev{\textbf{0.362}} & \cellcolor{litecarow}\rev{\textbf{15.81}} & \cellcolor{litecarow}\rev{\textbf{0.633}} & \cellcolor{litecarow}\rev{\textbf{0.441}} \\
\cmidrule(l){2-11}
 & \rev{HiCache (FE=3, $O$=2)} & \rev{20.00} & \rev{0.789} & \rev{0.211} & 16.85 & 0.677 & \rev{\textbf{0.348}} & \rev{15.47} & \rev{0.638} & \rev{\textbf{0.423}} \\
 & \rev{LiteCa-Hi (rank 1, w/o TTC)} & \rev{19.99} & \rev{0.791} & \rev{0.212} & \rev{16.88} & \rev{0.682} & \rev{0.351} & \rev{15.41} & \rev{0.639} & \rev{0.429} \\
 & \cellcolor{litecarow}LiteCa-Hi (rank 1) & \cellcolor{litecarow}\rev{\textbf{20.17}} & \cellcolor{litecarow}\rev{\textbf{0.793}} & \cellcolor{litecarow}\rev{\textbf{0.211}} & \cellcolor{litecarow}\textbf{17.25} & \cellcolor{litecarow}\rev{\textbf{0.692}} & \cellcolor{litecarow}0.354 & \cellcolor{litecarow}\rev{\textbf{16.15}} & \cellcolor{litecarow}\rev{\textbf{0.650}} & \cellcolor{litecarow}\rev{0.436} \\
\midrule
\multirow{6}{*}{\shortstack[c]{Qwen-Image\\2512}} & \rev{TaylorSeer (FE=5, $O$=2)} & \rev{22.91} & \rev{0.859} & \rev{0.128} & \rev{14.66} & 0.556 & 0.424 & \rev{9.09} & \rev{0.274} & \rev{0.719} \\
 & \rev{LiteCa-TS (rank 1, w/o TTC)} & \rev{22.93} & \rev{0.861} & \rev{0.127} & \rev{14.75} & \rev{0.558} & \rev{0.430} & \rev{9.37} & \rev{0.282} & \rev{0.716} \\
 & \cellcolor{litecarow}LiteCa-TS (rank 1) & \cellcolor{litecarow}\rev{\textbf{23.84}} & \cellcolor{litecarow}\rev{\textbf{0.875}} & \cellcolor{litecarow}\rev{\textbf{0.114}} & \cellcolor{litecarow}\rev{\textbf{17.83}} & \cellcolor{litecarow}\textbf{0.608} & \cellcolor{litecarow}\textbf{0.319} & \cellcolor{litecarow}\rev{\textbf{14.40}} & \cellcolor{litecarow}\rev{\textbf{0.495}} & \cellcolor{litecarow}\rev{\textbf{0.500}} \\
\cmidrule(l){2-11}
 & \rev{HiCache (FE=5, $O$=2)} & \rev{23.73} & \rev{0.856} & \rev{0.127} & 18.06 & 0.650 & 0.284 & \rev{13.88} & \rev{0.434} & \rev{0.486} \\
 & \rev{LiteCa-Hi (rank 1, w/o TTC)} & \rev{23.85} & \rev{\textbf{0.865}} & \rev{\textbf{0.125}} & \rev{18.43} & \rev{0.681} & \rev{0.291} & \rev{14.26} & \rev{0.477} & \rev{0.505} \\
 & \cellcolor{litecarow}LiteCa-Hi (rank 1) & \cellcolor{litecarow}\rev{\textbf{24.17}} & \cellcolor{litecarow}\rev{0.856} & \cellcolor{litecarow}\rev{0.135} & \cellcolor{litecarow}\rev{\textbf{20.02}} & \cellcolor{litecarow}\rev{\textbf{0.753}} & \cellcolor{litecarow}\rev{\textbf{0.249}} & \cellcolor{litecarow}\rev{\textbf{16.60}} & \cellcolor{litecarow}\rev{\textbf{0.555}} & \cellcolor{litecarow}\rev{\textbf{0.429}} \\
\bottomrule
\end{tabular}}
\end{table}

\FloatBarrier
\subsection[Readout linearization in Test-Time Correction: accuracy and cost]{\rev{Readout linearization in Test-Time Correction: accuracy and cost}}
\label{app:jvp-vs-iterative}

\begin{figure}[h]
\centering
\includegraphics[width=\linewidth]{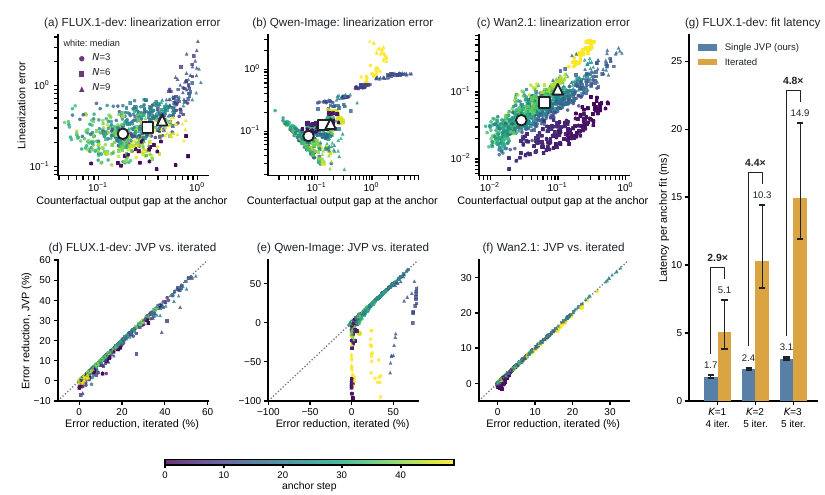}
\caption{\rev{\textbf{Accuracy and cost of the readout linearization.} Anchor fits of the closed-loop runs (TaylorSeer and HiCache, rank 1; FLUX.1-dev and Qwen-Image on DrawBench, Wan2.1 on VBench; $N=3$, 6, 9). Colour is the anchor step and the marker the interval.} \rev{(a--c) First-order readout error against the counterfactual output gap; white markers are the median of the deployed fits at each interval.} \rev{(d--f) Error reduction over $\lambda=1$ of the single-JVP coefficient and of the iterated fit; the dotted line marks equal reduction.} \rev{(g) Latency per anchor fit at ranks $K=1$--3 on FLUX.1-dev; tick labels give the median number of re-linearizations.}}
\label{fig:ttc-linearization}
\end{figure}

\rev{Test-Time Correction fits its coefficients with one first-order expansion of the readout at each anchor. We compare it with an iterated fit that re-linearizes the exact readout until convergence (Figure~\ref{fig:ttc-linearization}). The accuracy of this expansion is governed by the counterfactual output gap at the anchor, which grows with the skipping interval and is largest in the early steps. In the median over anchor fits, the single-JVP coefficient keeps 98--99\% of the iterated fit's error reduction on FLUX.1-dev and all of it on Wan2.1, where the gap stays small. On Qwen-Image the two fits agree where the gap stays below about 0.1 and diverge at the first anchors after the warm-up, so the median share kept falls from 95\% to 86\% between $N=3$ and $N=9$. At ranks 1--3 the single JVP is 2.9--4.8$\times$ faster than the iterated fit (Figure~\ref{fig:ttc-linearization}g).}

\FloatBarrier
\section{Efficiency and Practical Memory}
\label{app:analysis}
\label{sec:analysis}

\subsection{Peak memory under practical generation settings}

\begin{figure}[t]
\centering
\includegraphics[width=\linewidth]{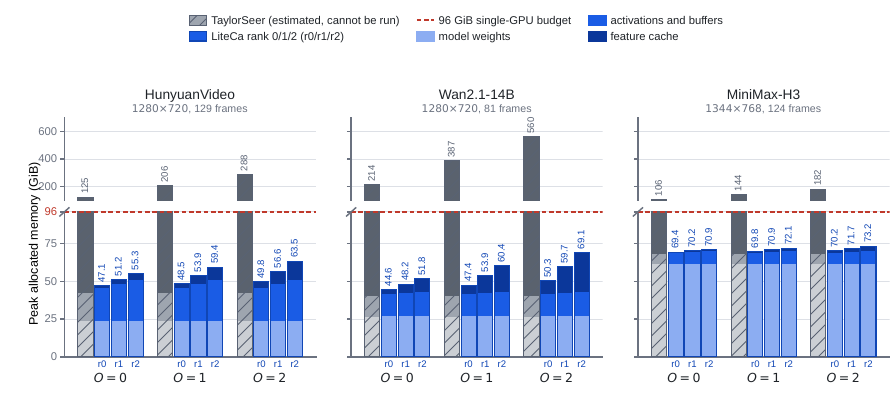}
\caption{\rev{\textbf{Peak GPU memory at each model's native generation setting.} Each bar splits into weights, activations and the feature cache; r0--r2 are LiteCa at ranks 0--2. The dashed line is the 96~GiB budget. Hatched TaylorSeer bars are estimates, since those runs exceed the budget and cannot be measured.}}
\label{fig:videomemory}
\end{figure}

We further compare the GPU memory usage of Wan, HunyuanVideo, and MiniMax under their default model settings. For long-video and high-resolution generation, we measure the total GPU memory usage, including both model inference and cache memory overhead, and compare it against the available GPU memory limit. Figure~\ref{fig:videomemory} reports the result. Under memory-intensive settings, the total memory usage of the original caching methods can approach or exceed the hardware limit. In contrast, LiteCa substantially reduces the additional memory overhead introduced by caching, allowing the models to support longer videos or higher-resolution generation under the same GPU memory budget.

\subsection[Memory over the denoising loop]{\rev{Memory over the denoising loop}}
\label{app:loop-memory}

\begin{figure}[t]
\centering
\includegraphics[width=\linewidth]{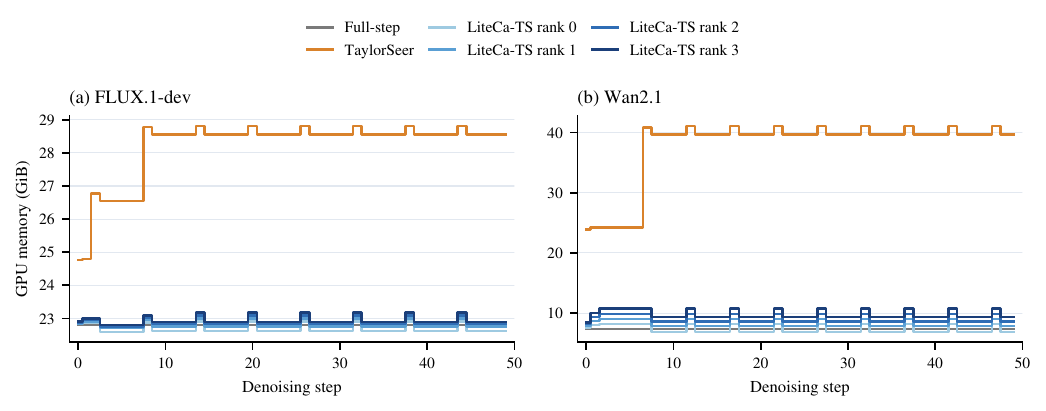}
\caption{\rev{\textbf{Peak GPU memory within each denoising step}, including model weights. (a) FLUX.1-dev, $1024^2$, FE=3, $N$=6, $O$=2. (b) Wan2.1-1.3B, $832\times480$, 81 frames, FE=8, $N$=5, $O$=1.}}
\label{fig:loopmemory}
\end{figure}

\rev{Figure~\ref{fig:loopmemory} tracks allocated GPU memory over one generation for full-step inference, TaylorSeer and LiteCa-TS (ranks 0--3) on FLUX.1-dev and Wan2.1. TaylorSeer's peak exceeds the full-step peak by its cache, while LiteCa peaks at the anchor steps and stays well below TaylorSeer. Skipped steps use less memory, since no transformer block runs.} 

\FloatBarrier
\section{Full Quantitative Tables}
\label{app:fulltables}

\subsection{Text-to-image full rank sweep}
\label{app:fullsweep}

Tables~\ref{tab:t2i} and~\ref{tab:t2v} show a single LiteCa row per host block, the rank that wins the most of PSNR, SSIM and LPIPS inside that block. The two tables below are the same runs with every measured rank kept, so the whole trade-off is visible rather than its argmax: the cache column grows linearly with the rank while the quality columns saturate, and on several blocks the best rank on one metric is not the best on another. Nothing is recomputed here; these are the rows the main tables were reduced from. \rev{With a single configuration, rank 1 for every model and host, LiteCa still reduces the cache by 95.6--98.4\%, is faster than its host in all ten model--host pairs of Tables~\ref{tab:t2i} and~\ref{tab:t2v}, and improves SSIM in all ten and PSNR in nine (Wan2.1 with HiCache is 0.01~dB lower).}

\begin{table}[h]
\centering
\caption{\textbf{Full rank sweep, text-to-image.} Every LiteCa rank we measured, on the same runs and the same anchor replay as Table~\ref{tab:t2i}, which keeps one row per block and leaves Z-Image entirely to this table. Bold is the best value in a host block and underline the second best.}
\label{tab:t2i-full}
\setlength{\tabcolsep}{4pt}
\renewcommand{\arraystretch}{1.15}
\resizebox{\linewidth}{!}{%
\begin{tabular}{llccccccc}
\toprule
\multirow{2}{*}{Model} & \multirow{2}{*}{Method} & \multicolumn{4}{c}{Efficiency} & \multicolumn{3}{c}{Visual Retention} \\
\cmidrule(lr){3-6}\cmidrule(lr){7-9}
 & & \shortstack{Cache$\downarrow$\\(GiB)} & \shortstack{Reduction$\uparrow$\\(\%)} & \shortstack{Latency$\downarrow$\\(s)} & Speedup$\uparrow$ & PSNR$\uparrow$ & SSIM$\uparrow$ & LPIPS$\downarrow$ \\
\midrule
\multirow{13}{*}{FLUX.1-dev} & Full-step (100\% steps) & --- & --- & 16.305 & 1.00$\times$ & --- & --- & --- \\
\cmidrule(l){2-9}
 & TaylorSeer (FE=3, $N$=6, $O$=2) & 6.012 & --- & 4.263 & 3.83$\times$ & 16.0339 & 0.6501 & 0.3899 \\
 & LiteCa-TS (rank 0) & \textbf{0.070} & 98.83 & \textbf{3.262} & 5.00$\times$ & 16.1928 & 0.6634 & 0.3792 \\
 & LiteCa-TS (rank 1) & \underline{0.141} & 97.66 & \underline{3.345} & 4.88$\times$ & \underline{16.9191} & \textbf{0.6797} & \textbf{0.3625} \\
 & LiteCa-TS (rank 2) & 0.211 & 96.49 & 3.391 & 4.81$\times$ & 16.8284 & \underline{0.6733} & 0.3655 \\
 & LiteCa-TS (rank 3) & 0.281 & 95.32 & 3.455 & 4.72$\times$ & 16.8769 & 0.6714 & 0.3660 \\
 & LiteCa-TS (rank 7) & 0.562 & 90.64 & 3.807 & 4.28$\times$ & \textbf{16.9959} & 0.6709 & \underline{0.3652} \\
\cmidrule(l){2-9}
 & HiCache (FE=3, $N$=6, $O$=2) & 6.012 & --- & 4.277 & 3.81$\times$ & 16.8502 & 0.6773 & \textbf{0.3479} \\
 & LiteCa-Hi (rank 0) & \textbf{0.070} & 98.83 & \textbf{3.262} & 5.00$\times$ & 16.9983 & \underline{0.6881} & \textbf{0.3479} \\
 & LiteCa-Hi (rank 1) & \underline{0.141} & 97.66 & \underline{3.343} & 4.88$\times$ & \textbf{17.2545} & \textbf{0.6917} & \underline{0.3544} \\
 & LiteCa-Hi (rank 2) & 0.211 & 96.49 & 3.393 & 4.81$\times$ & 17.0573 & 0.6847 & 0.3550 \\
 & LiteCa-Hi (rank 3) & 0.281 & 95.32 & 3.453 & 4.72$\times$ & 17.0926 & 0.6807 & 0.3578 \\
 & LiteCa-Hi (rank 7) & 0.562 & 90.64 & 3.807 & 4.28$\times$ & \underline{17.1030} & 0.6769 & 0.3588 \\
\midrule
\multirow{9}{*}{\shortstack[c]{Qwen-Image\\2512}} & Full-step (100\% steps) & --- & --- & 31.526 & 1.00$\times$ & --- & --- & --- \\
\cmidrule(l){2-9}
 & TaylorSeer (FE=5, $N$=6, $O$=2) & 16.926 & --- & 11.566 & 2.73$\times$ & 14.655 & 0.556 & 0.424 \\
 & LiteCa-TS (rank 0) & \rev{\textbf{0.141}} & \rev{99.17} & \textbf{9.611} & 3.28$\times$ & 11.732 & 0.413 & 0.579 \\
 & LiteCa-TS (rank 1) & \rev{\underline{0.281}} & \rev{98.34} & \underline{9.843} & 3.20$\times$ & \underline{17.827} & \underline{0.608} & \underline{0.319} \\
 & LiteCa-TS (rank 2) & \rev{0.422} & \rev{97.51} & 10.039 & 3.14$\times$ & \textbf{18.194} & \textbf{0.694} & \textbf{0.282} \\
\cmidrule(l){2-9}
 & HiCache (FE=5, $N$=6, $O$=2) & 16.926 & --- & 12.959 & 2.43$\times$ & 18.063 & 0.650 & 0.284 \\
 & LiteCa-Hi (rank 0) & \rev{\textbf{0.141}} & \rev{99.17} & \textbf{9.632} & 3.27$\times$ & 16.207 & 0.601 & 0.382 \\
 & LiteCa-Hi (rank 1) & \rev{\underline{0.281}} & \rev{98.34} & \underline{9.892} & 3.19$\times$ & \underline{20.017} & \textbf{0.753} & \textbf{0.249} \\
 & LiteCa-Hi (rank 2) & \rev{0.422} & \rev{97.51} & 10.205 & 3.09$\times$ & \textbf{20.019} & \underline{0.728} & \underline{0.255} \\
\midrule
\multirow{11}{*}{Z-Image} & Full-step (100\% steps) & --- & --- & 32.086 & 1.00$\times$ & --- & --- & --- \\
\cmidrule(l){2-9}
 & TaylorSeer (FE=5, $N$=6, $O$=2) & 10.646 & --- & 11.305 & 2.84$\times$ & 15.202 & 0.6063 & 0.4576 \\
 & LiteCa-TS (rank 0) & \textbf{0.003} & 99.97 & \textbf{9.089} & 3.53$\times$ & 15.578 & 0.6238 & \underline{0.4335} \\
 & LiteCa-TS (rank 1) & \underline{0.358} & 96.64 & \underline{9.763} & 3.29$\times$ & \underline{15.691} & \underline{0.6255} & \textbf{0.4312} \\
 & LiteCa-TS (rank 2) & 0.535 & 94.97 & 11.466 & 2.80$\times$ & \textbf{15.701} & \textbf{0.6261} & 0.4342 \\
 & LiteCa-TS (rank 3) & 0.713 & 93.31 & 10.350 & 3.10$\times$ & 15.648 & 0.6236 & 0.4363 \\
\cmidrule(l){2-9}
 & HiCache (FE=5, $N$=6, $O$=2) & 10.646 & --- & 10.894 & 2.95$\times$ & 16.184 & 0.6228 & 0.4076 \\
 & LiteCa-Hi (rank 0) & \textbf{0.003} & 99.97 & \textbf{9.226} & 3.48$\times$ & \underline{16.825} & 0.6477 & \textbf{0.3943} \\
 & LiteCa-Hi (rank 1) & \underline{0.358} & 96.64 & \underline{9.753} & 3.29$\times$ & \textbf{16.850} & 0.6457 & 0.3971 \\
 & LiteCa-Hi (rank 2) & 0.535 & 94.97 & 11.220 & 2.86$\times$ & 16.820 & \textbf{0.6495} & \underline{0.3956} \\
 & LiteCa-Hi (rank 3) & 0.713 & 93.31 & 10.360 & 3.10$\times$ & 16.795 & \underline{0.6490} & \underline{0.3956} \\
\bottomrule
\end{tabular}}
\end{table}

\subsection{Text-to-video full rank sweep}
Table~\ref{tab:t2v-full} reports the complete rank sweep for all text-to-video models under the same settings and anchor schedules as Table~\ref{tab:t2v}. Cache memory increases linearly with rank, yet LiteCa retains a $91.1$--$99.2\%$ reduction across all evaluated configurations. HunyuanVideo consistently benefits from additional components, \rev{as does MiniMax-H3 with TaylorSeer, whereas MiniMax-H3 with HiCache changes little beyond rank 1 and Wan2.1 is best at rank 1 with TaylorSeer and at rank 0 with HiCache}, indicating that the optimal rank depends on both the model and the host method. Nevertheless, compact LiteCa configurations achieve competitive or improved generation quality while preserving the inference speedup.

\begin{table}[h]
\centering
\caption{\textbf{Full rank sweep, text-to-video.} Every LiteCa rank we measured, on the same runs and the same anchor replay as Table~\ref{tab:t2v}. Bold is the best value in a host block and underline the second best.}
\label{tab:t2v-full}
\setlength{\tabcolsep}{4pt}
\renewcommand{\arraystretch}{1.15}
\resizebox{\linewidth}{!}{%
\begin{tabular}{llcccccccc}
\toprule
\multirow{2}{*}{Model} & \multirow{2}{*}{Method} & \multicolumn{4}{c}{Efficiency} & \multicolumn{3}{c}{Visual Retention} \\
\cmidrule(lr){3-6}\cmidrule(lr){7-9}
 & & \shortstack{Cache$\downarrow$\\(GiB)} & \shortstack{Reduction$\uparrow$\\(\%)} & \shortstack{Latency$\downarrow$\\(s)} & Speedup$\uparrow$ & PSNR$\uparrow$ & SSIM$\uparrow$ & LPIPS$\downarrow$ \\
\midrule
\multirow{11}{*}{HunyuanVideo} & Full-step (100\% steps) & --- & --- & 134.023 & 1.00$\times$ & --- & --- & --- \\
\cmidrule(l){2-9}
 & TaylorSeer (FE=5, $N$=5, $O$=1) & 28.367 & --- & 42.987 & 3.12$\times$ & 20.9992 & 0.7440 & 0.2187 \\
 & LiteCa-TS (rank 0) & \textbf{0.233} & 99.18 & \textbf{38.373} & 3.49$\times$ & 21.5661 & 0.7604 & 0.2076 \\
 & LiteCa-TS (rank 1) & \underline{0.467} & 98.35 & \underline{38.717} & 3.46$\times$ & 22.0697 & 0.7722 & 0.1975 \\
 & LiteCa-TS (rank 2) & 0.700 & 97.53 & 39.06 & 3.43$\times$ & \underline{22.4016} & \underline{0.7799} & \underline{0.1917} \\
 & LiteCa-TS (rank 3) & 0.934 & 96.71 & 39.023 & 3.43$\times$ & \textbf{22.4468} & \textbf{0.7807} & \textbf{0.1907} \\
\cmidrule(l){2-9}
 & HiCache (FE=5, $N$=5, $O$=1) & 28.367 & --- & 41.736 & 3.21$\times$ & 22.1183 & 0.7633 & 0.1969 \\
 & LiteCa-Hi (rank 0) & \textbf{0.233} & 99.18 & \textbf{38.314} & 3.50$\times$ & 22.5507 & 0.7766 & 0.1936 \\
 & LiteCa-Hi (rank 1) & \underline{0.467} & 98.35 & \underline{38.889} & 3.45$\times$ & 22.8142 & 0.7832 & 0.1930 \\
 & LiteCa-Hi (rank 2) & 0.700 & 97.53 & 39.16 & 3.42$\times$ & \underline{22.9626} & \underline{0.7875} & \textbf{0.1922} \\
 & LiteCa-Hi (rank 3) & 0.934 & 96.71 & 39.019 & 3.43$\times$ & \textbf{22.9715} & \textbf{0.7876} & \underline{0.1923} \\
\midrule
\multirow{11}{*}{Wan2.1} & Full-step (100\% steps) & --- & --- & 131.113 & 1.00$\times$ & --- & --- & --- \\
\cmidrule(l){2-9}
 & TaylorSeer (FE=8, $N$=5, $O$=1) & 33.742 & --- & 43.620 & 3.01$\times$ & \underline{21.9269} & 0.8083 & \underline{0.1332} \\
 & LiteCa-TS (rank 0) & \textbf{0.750} & 97.78 & \textbf{42.343} & 3.10$\times$ & 21.9233 & \underline{0.8100} & 0.1343 \\
 & LiteCa-TS (rank 1) & \underline{1.500} & 95.56 & \underline{42.687} & 3.07$\times$ & \textbf{21.9881} & \textbf{0.8121} & \textbf{0.1319} \\
 & LiteCa-TS (rank 2) & 2.249 & 93.33 & 42.976 & 3.05$\times$ & 21.7610 & 0.8070 & 0.1355 \\
 & LiteCa-TS (rank 3) & 2.999 & 91.11 & 43.124 & 3.04$\times$ & 21.8496 & 0.8089 & 0.1334 \\
\cmidrule(l){2-9}
 & HiCache (FE=8, $N$=5, $O$=1) & 33.742 & --- & 46.066 & 2.85$\times$ & \underline{23.7717} & 0.8381 & \textbf{0.1057} \\
 & LiteCa-Hi (rank 0) & \textbf{0.750} & 97.78 & \textbf{42.369} & 3.09$\times$ & \textbf{23.8067} & \textbf{0.8437} & \underline{0.1076} \\
 & LiteCa-Hi (rank 1) & \underline{1.500} & 95.56 & \underline{42.742} & 3.07$\times$ & 23.7575 & \underline{0.8416} & 0.1081 \\
 & LiteCa-Hi (rank 2) & 2.249 & 93.33 & 43.040 & 3.05$\times$ & 23.5721 & 0.8412 & 0.1079 \\
 & LiteCa-Hi (rank 3) & 2.999 & 91.11 & 43.279 & 3.03$\times$ & 23.5689 & 0.8410 & 0.1077 \\
\midrule
\multirow{11}{*}{MiniMax-H3} & Full-step (100\% steps) & --- & --- & 123.70 & 1.00$\times$ & --- & --- & --- \\
\cmidrule(l){2-9}
 & TaylorSeer (FE=8, $N$=5, $O$=1) & 19.560 & --- & 45.05 & 2.75$\times$ & 19.522 & 0.6428 & 0.2453 \\
 & LiteCa-TS (rank 0) & \textbf{0.196} & 99.00 & \textbf{40.48} & 3.06$\times$ & 19.819 & 0.6485 & 0.2439 \\
 & LiteCa-TS (rank 1) & \underline{0.391} & 98.00 & \underline{41.23} & 3.00$\times$ & 20.040 & 0.6544 & 0.2396 \\
 & LiteCa-TS (rank 2) & 0.587 & 97.00 & 41.56 & 2.98$\times$ & \underline{20.185} & \underline{0.6583} & \underline{0.2376} \\
 & LiteCa-TS (rank 3) & 0.782 & 96.00 & 41.91 & 2.95$\times$ & \textbf{20.230} & \textbf{0.6586} & \textbf{0.2371} \\
\cmidrule(l){2-9}
 & HiCache (FE=8, $N$=5, $O$=1) & 19.560 & --- & 43.32 & 2.86$\times$ & 20.334 & 0.6635 & 0.2245 \\
 & LiteCa-Hi (rank 0) & \textbf{0.196} & 99.00 & \textbf{40.73} & 3.04$\times$ & 20.737 & 0.6728 & \underline{0.2228} \\
 & LiteCa-Hi (rank 1) & \underline{0.391} & 98.00 & \underline{40.97} & 3.02$\times$ & \underline{20.872} & \textbf{0.6758} & \textbf{0.2227} \\
 & LiteCa-Hi (rank 2) & 0.587 & 97.00 & 41.36 & 2.99$\times$ & 20.826 & 0.6738 & 0.2238 \\
 & LiteCa-Hi (rank 3) & 0.782 & 96.00 & 42.39 & 2.92$\times$ & \textbf{20.893} & \underline{0.6754} & \underline{0.2228} \\
\bottomrule
\end{tabular}}
\end{table}

\FloatBarrier
\subsection{Rank sensitivity with memory-efficient methods}
\label{app:extensions-full}

Table~\ref{tab:extensions} reports the lowest-rank LiteCa configuration for CG-Taylor and FreqCa, while Table~\ref{tab:extensions-full} provides the complete sweep. \rev{For CG-Taylor at $\tau{=}0.30$, rank 1 gives the best SSIM and LPIPS; higher ranks yield only a small PSNR increase and reduce the other two metrics.} FreqCa changes by less than $0.008$~dB across all evaluated ranks. Since cache memory grows linearly with rank, the lowest-rank setting provides the clearest quality--memory trade-off for both methods.

\begin{table}[h]
\centering\small
\caption{\textbf{Rank sweep with existing memory-efficient methods} on FLUX.1-dev over DrawBench-200. Total includes the feature cache and gate basis, and $\Delta$ is relative to the corresponding host. Latency is the median over prompts for the $\tau{=}0.30$ and FreqCa blocks, which were timed on a different machine; the $\tau{=}0.13$ block is the mean of three timed runs after three warm-ups on an idle GPU, timing the diffusion loop only. Seconds are comparable within a block, not across blocks. \textbf{Bold} and \underline{underline} mark the best and second-best visual-retention results within each block. \rev{The rank-1 rows are reported in Table~\ref{tab:extensions}.}}
\label{tab:extensions-full}
\setlength{\tabcolsep}{5pt}
\renewcommand{\arraystretch}{1.05}
\resizebox{\linewidth}{!}{%
\begin{tabular}{llccccccc}
\toprule
\multirow{2}{*}{Host} & \multirow{2}{*}{LiteCa} & \multicolumn{4}{c}{Efficiency} & \multicolumn{3}{c}{Visual Retention} \\
\cmidrule(lr){3-6}\cmidrule(lr){7-9}
 & & \shortstack{Cache\\(MiB)} & \shortstack{Total\\(GiB)} & \shortstack{$\Delta$\\(\%)} & \shortstack{Latency$\downarrow$\\(s)} & PSNR$\uparrow$ & SSIM$\uparrow$ & LPIPS$\downarrow$ \\
\midrule
\multirow{5}{*}{\shortstack[l]{CG-Taylor\\$\tau=0.13$}} & --- (host) & 96 & 0.0938 & --- & 4.447 & 21.5973 & 0.8199 & \textbf{0.1771} \\
 & \cellcolor{litecarow}\rev{rank 1} & \cellcolor{litecarow}144 & \cellcolor{litecarow}0.1415 & \cellcolor{litecarow}$+50.9$ & \cellcolor{litecarow}4.534 & \cellcolor{litecarow}22.0593 & \cellcolor{litecarow}0.8207 & \cellcolor{litecarow}\underline{0.1848} \\
 & \cellcolor{litecarow}\rev{rank 2} & \cellcolor{litecarow}192 & \cellcolor{litecarow}0.1892 & \cellcolor{litecarow}$+101.7$ & \cellcolor{litecarow}4.581 & \cellcolor{litecarow}22.1366 & \cellcolor{litecarow}\textbf{0.8212} & \cellcolor{litecarow}0.1863 \\
 & \cellcolor{litecarow}\rev{rank 3} & \cellcolor{litecarow}240 & \cellcolor{litecarow}0.2370 & \cellcolor{litecarow}$+152.7$ & \cellcolor{litecarow}4.646 & \cellcolor{litecarow}\textbf{22.1588} & \cellcolor{litecarow}\underline{0.8212} & \cellcolor{litecarow}0.1871 \\
 & \cellcolor{litecarow}\rev{rank 4} & \cellcolor{litecarow}288 & \cellcolor{litecarow}0.2847 & \cellcolor{litecarow}$+203.5$ & \cellcolor{litecarow}4.717 & \cellcolor{litecarow}\underline{22.1554} & \cellcolor{litecarow}0.8209 & \cellcolor{litecarow}0.1875 \\
\midrule
\multirow{5}{*}{\shortstack[l]{CG-Taylor\\$\tau=0.30$}} & --- (host) & 96 & 0.0938 & --- & 4.078 & 17.5287 & 0.6460 & 0.4228 \\
 & \cellcolor{litecarow}\rev{rank 1} & \cellcolor{litecarow}144 & \cellcolor{litecarow}0.1415 & \cellcolor{litecarow}$+50.9$ & \cellcolor{litecarow}4.036 & \cellcolor{litecarow}19.1485 & \cellcolor{litecarow}\textbf{0.7156} & \cellcolor{litecarow}\textbf{0.3329} \\
 & \cellcolor{litecarow}\rev{rank 2} & \cellcolor{litecarow}192 & \cellcolor{litecarow}0.1892 & \cellcolor{litecarow}$+101.7$ & \cellcolor{litecarow}4.009 & \cellcolor{litecarow}19.2309 & \cellcolor{litecarow}\underline{0.7087} & \cellcolor{litecarow}\underline{0.3644} \\
 & \cellcolor{litecarow}\rev{rank 3} & \cellcolor{litecarow}240 & \cellcolor{litecarow}0.2370 & \cellcolor{litecarow}$+152.7$ & \cellcolor{litecarow}4.154 & \cellcolor{litecarow}\underline{19.2694} & \cellcolor{litecarow}0.7054 & \cellcolor{litecarow}0.3741 \\
 & \cellcolor{litecarow}\rev{rank 4} & \cellcolor{litecarow}288 & \cellcolor{litecarow}0.2847 & \cellcolor{litecarow}$+203.5$ & \cellcolor{litecarow}4.215 & \cellcolor{litecarow}\textbf{19.2700} & \cellcolor{litecarow}0.7021 & \cellcolor{litecarow}0.3821 \\
\midrule
\multirow{5}{*}{FreqCa} & --- (host) & 144 & 0.1406 & --- & 3.291 & 17.1586 & 0.6800 & \textbf{0.3469} \\
 & \cellcolor{litecarow}\rev{rank 1} & \cellcolor{litecarow}288 & \cellcolor{litecarow}0.2821 & \cellcolor{litecarow}$+100.6$ & \cellcolor{litecarow}3.451 & \cellcolor{litecarow}17.2247 & \cellcolor{litecarow}0.6837 & \cellcolor{litecarow}\underline{0.3475} \\
 & \cellcolor{litecarow}\rev{rank 2} & \cellcolor{litecarow}360 & \cellcolor{litecarow}0.3533 & \cellcolor{litecarow}$+151.3$ & \cellcolor{litecarow}3.596 & \cellcolor{litecarow}17.2317 & \cellcolor{litecarow}0.6840 & \cellcolor{litecarow}0.3477 \\
 & \cellcolor{litecarow}\rev{rank 3} & \cellcolor{litecarow}432 & \cellcolor{litecarow}0.4245 & \cellcolor{litecarow}$+201.9$ & \cellcolor{litecarow}3.681 & \cellcolor{litecarow}\textbf{17.2326} & \cellcolor{litecarow}\underline{0.6840} & \cellcolor{litecarow}0.3477 \\
 & \cellcolor{litecarow}\rev{rank 4} & \cellcolor{litecarow}504 & \cellcolor{litecarow}0.4957 & \cellcolor{litecarow}$+252.6$ & \cellcolor{litecarow}3.740 & \cellcolor{litecarow}\underline{17.2323} & \cellcolor{litecarow}\textbf{0.6841} & \cellcolor{litecarow}0.3477 \\
\bottomrule
\end{tabular}}
\end{table}

\FloatBarrier
\section[Additional Quality Metrics]{\rev{Additional Quality Metrics}}
\label{app:quality}

\rev{This section reports reference-free quality: ImageReward and CLIPScore for text-to-image, and VBench for text-to-video.}

\paragraph{\rev{Protocol.}} \rev{We score the DrawBench-200 images of FLUX.1-dev and Qwen-Image-2512 at $N=3$, 6 and 9 with ImageReward and CLIPScore, and the videos of Table~\ref{tab:t2v-full} on 944 VBench prompts with one video per prompt.}

\paragraph{\rev{Results.}} \rev{LiteCa improves ImageReward and CLIPScore over the host in every configuration at $N=9$, where Test-Time Correction accounts for the gain (Table~\ref{tab:ir-clip}).} \rev{At $N=3$ and $N=6$ the differences stay within 0.03 ImageReward and 0.2 CLIPScore, except Qwen-Image with TaylorSeer at $N=6$, where LiteCa raises ImageReward from 0.82 to 1.05.} \rev{On VBench, LiteCa stays within 0.10 of its host on subject consistency, temporal flickering and motion smoothness, and within 0.39 on background consistency, and in the configurations of Table~\ref{tab:t2v} its total is 0.03--0.34 below the host (Table~\ref{tab:vbench-quality}).}

\begin{table}[h]
\centering
\caption{\rev{\textbf{ImageReward and CLIPScore, text-to-image.} DrawBench-200, LiteCa rank 1. ``w/o TTC'' is the same LiteCa cache with every coefficient fixed to $\lambda=1$.} \rev{The $N=6$ rows are the runs of Table~\ref{tab:t2i-full}.} Bold is the best value in a host block.}
\label{tab:ir-clip}
\setlength{\tabcolsep}{4pt}
\renewcommand{\arraystretch}{1.12}
\revcolor
\begin{tabular}{lllcc}
\toprule
Model & \rev{Setting} & \rev{Method} & \rev{ImageReward$\uparrow$} & \rev{CLIPScore$\uparrow$} \\
\midrule
\multirow{19}{*}{FLUX.1-dev} & Full-step & --- & \rev{0.9788} & \rev{43.854} \\
\cmidrule(l){2-5}
 & \rev{FE=3, $N$=3, $O$=2} & TaylorSeer & \rev{0.9955} & \rev{43.777} \\
 &  & \rev{LiteCa-TS (rank 1, w/o TTC)} & \rev{\textbf{0.9977}} & \rev{\textbf{43.930}} \\
 &  & \rev{LiteCa-TS (rank 1)} & \rev{0.9940} & \rev{43.802} \\
\cmidrule(l){2-5}
 & \rev{FE=3, $N$=3, $O$=2} & \rev{HiCache} & \rev{0.9891} & \rev{43.834} \\
 &  & \rev{LiteCa-Hi (rank 1, w/o TTC)} & \rev{\textbf{1.0003}} & \rev{43.818} \\
 &  & \rev{LiteCa-Hi (rank 1)} & \rev{0.9898} & \rev{\textbf{43.843}} \\
\cmidrule(l){2-5}
 & \rev{FE=3, $N$=6, $O$=2} & TaylorSeer & \rev{\textbf{0.9859}} & \rev{\textbf{43.866}} \\
 &  & \rev{LiteCa-TS (rank 1, w/o TTC)} & \rev{0.9787} & \rev{43.709} \\
 &  & \rev{LiteCa-TS (rank 1)} & \rev{0.9650} & \rev{43.803} \\
\cmidrule(l){2-5}
 & \rev{FE=3, $N$=6, $O$=2} & \rev{HiCache} & \rev{0.9684} & \rev{43.732} \\
 &  & \rev{LiteCa-Hi (rank 1, w/o TTC)} & \rev{0.9487} & \rev{43.707} \\
 &  & LiteCa-Hi (rank 1) & \rev{\textbf{0.9872}} & \rev{\textbf{43.848}} \\
\cmidrule(l){2-5}
 & \rev{FE=3, $N$=9, $O$=2} & \rev{TaylorSeer} & \rev{0.8351} & \rev{43.182} \\
 &  & \rev{LiteCa-TS (rank 1, w/o TTC)} & \rev{0.8022} & \rev{43.041} \\
 &  & LiteCa-TS (rank 1) & \rev{\textbf{0.8977}} & \rev{\textbf{43.810}} \\
\cmidrule(l){2-5}
 & \rev{FE=3, $N$=9, $O$=2} & \rev{HiCache} & \rev{0.8604} & \rev{43.574} \\
 &  & \rev{LiteCa-Hi (rank 1, w/o TTC)} & \rev{0.8607} & \rev{43.512} \\
 &  & LiteCa-Hi (rank 1) & \rev{\textbf{0.9001}} & \rev{\textbf{43.746}} \\
\midrule
\multirow{19}{*}{\shortstack[c]{Qwen-Image\\2512}} & Full-step & --- & \rev{1.0999} & \rev{44.833} \\
\cmidrule(l){2-5}
 & \rev{FE=5, $N$=3, $O$=2} & TaylorSeer & \rev{\textbf{1.1029}} & \rev{\textbf{44.875}} \\
 &  & \rev{LiteCa-TS (rank 1, w/o TTC)} & \rev{1.0946} & \rev{44.860} \\
 &  & \rev{LiteCa-TS (rank 1)} & \rev{1.0917} & \rev{44.846} \\
\cmidrule(l){2-5}
 & \rev{FE=5, $N$=3, $O$=2} & \rev{HiCache} & \rev{\textbf{1.1078}} & \rev{\textbf{44.949}} \\
 &  & \rev{LiteCa-Hi (rank 1, w/o TTC)} & \rev{1.0928} & \rev{44.944} \\
 &  & LiteCa-Hi (rank 1) & \rev{1.0867} & \rev{44.882} \\
\cmidrule(l){2-5}
 & \rev{FE=5, $N$=6, $O$=2} & TaylorSeer & \rev{0.8186} & \rev{42.743} \\
 &  & \rev{LiteCa-TS (rank 1, w/o TTC)} & \rev{0.8433} & \rev{42.961} \\
 &  & \rev{LiteCa-TS (rank 1)} & \rev{\textbf{1.0539}} & \rev{\textbf{44.564}} \\
\cmidrule(l){2-5}
 & \rev{FE=5, $N$=6, $O$=2} & \rev{HiCache} & \rev{\textbf{1.0942}} & \rev{44.585} \\
 &  & \rev{LiteCa-Hi (rank 1, w/o TTC)} & \rev{1.0650} & \rev{44.373} \\
 &  & LiteCa-Hi (rank 1) & \rev{1.0655} & \rev{\textbf{44.779}} \\
\cmidrule(l){2-5}
 & \rev{FE=5, $N$=9, $O$=2} & TaylorSeer & \rev{$-$0.6674} & \rev{37.923} \\
 &  & \rev{LiteCa-TS (rank 1, w/o TTC)} & \rev{$-$0.9000} & \rev{37.323} \\
 &  & \rev{LiteCa-TS (rank 1)} & \rev{\textbf{0.7544}} & \rev{\textbf{42.840}} \\
\cmidrule(l){2-5}
 & \rev{FE=5, $N$=9, $O$=2} & \rev{HiCache} & \rev{0.7720} & \rev{42.502} \\
 &  & \rev{LiteCa-Hi (rank 1, w/o TTC)} & \rev{0.7059} & \rev{42.623} \\
 &  & LiteCa-Hi (rank 1) & \rev{\textbf{0.9942}} & \rev{\textbf{44.020}} \\
\bottomrule
\end{tabular}
\end{table}

\begin{table}[h]
\centering
\caption{\rev{\textbf{VBench, quality dimensions and total scores (\%).} 944 VBench prompts, one video per prompt, same settings, anchor schedules and ranks as Table~\ref{tab:t2v-full}.} \rev{Total is the official weighted score (Quality : Semantic $=4:1$).} Bold is the best value in a host block.}
\label{tab:vbench-quality}
\setlength{\tabcolsep}{3pt}
\renewcommand{\arraystretch}{1.15}
\resizebox{\linewidth}{!}{%
\revcolor
\begin{tabular}{llcccccccccc}
\toprule
\rev{Model} & \rev{Method} & \rev{\shortstack{Total}} & \rev{\shortstack{Quality}} & \rev{\shortstack{Semantic}} & \rev{\shortstack{Subj.\\cons.}} & \rev{\shortstack{Bg.\\cons.}} & \rev{\shortstack{Temp.\\flicker}} & \rev{\shortstack{Motion\\smooth.}} & \rev{\shortstack{Dynamic\\degree}} & \rev{\shortstack{Aesth.\\quality}} & \rev{\shortstack{Imaging\\quality}} \\
\midrule
\multirow{11}{*}{HunyuanVideo} & \rev{Full-step} & \rev{81.40} & \rev{84.00} & \rev{70.97} & \rev{95.98} & \rev{96.41} & \rev{99.19} & \rev{98.99} & \rev{70.83} & \rev{60.62} & \rev{64.35} \\
\cmidrule(l){2-12}
 & TaylorSeer & \rev{\textbf{81.02}} & \rev{\textbf{83.59}} & \rev{\textbf{70.71}} & \rev{95.84} & \rev{\textbf{96.60}} & \rev{99.20} & \rev{99.01} & \rev{68.06} & \rev{\textbf{60.14}} & \rev{\textbf{63.36}} \\
 & LiteCa-TS (rank 0) & \rev{80.80} & \rev{83.43} & \rev{70.32} & \rev{\textbf{95.86}} & \rev{96.48} & \rev{99.23} & \rev{\textbf{99.06}} & \rev{68.06} & \rev{60.13} & \rev{62.17} \\
 & \rev{LiteCa-TS (rank 1)} & \rev{80.77} & \rev{83.45} & \rev{70.06} & \rev{95.79} & \rev{96.25} & \rev{99.23} & \rev{99.04} & \rev{\textbf{69.44}} & \rev{60.07} & \rev{62.15} \\
 & LiteCa-TS (rank 2) & \rev{80.78} & \rev{83.42} & \rev{70.20} & \rev{95.74} & \rev{96.21} & \rev{\textbf{99.24}} & \rev{99.05} & \rev{\textbf{69.44}} & \rev{60.13} & \rev{61.98} \\
 & \rev{LiteCa-TS (rank 3)} & 80.74 & \rev{83.45} & \rev{69.91} & \rev{95.78} & \rev{96.31} & \rev{99.23} & \rev{99.05} & \rev{\textbf{69.44}} & \rev{60.11} & \rev{62.03} \\
\cmidrule(l){2-12}
 & \rev{HiCache} & \rev{\textbf{80.80}} & \rev{\textbf{83.46}} & \rev{70.15} & \rev{95.72} & \rev{96.22} & \rev{99.18} & \rev{99.00} & \rev{\textbf{69.44}} & \rev{\textbf{60.00}} & \rev{\textbf{62.67}} \\
 & \rev{LiteCa-Hi (rank 0)} & \rev{80.66} & \rev{83.30} & \rev{70.10} & \rev{95.66} & \rev{\textbf{96.36}} & \rev{99.22} & \rev{99.07} & \rev{\textbf{69.44}} & \rev{59.82} & \rev{61.37} \\
 & LiteCa-Hi (rank 1) & \rev{80.53} & \rev{83.21} & \rev{69.84} & \rev{95.71} & \rev{96.21} & \rev{\textbf{99.25}} & \rev{\textbf{99.10}} & \rev{\textbf{69.44}} & \rev{59.66} & \rev{60.87} \\
 & LiteCa-Hi (rank 2) & \rev{80.56} & \rev{83.09} & \rev{\textbf{70.44}} & \rev{95.74} & \rev{96.07} & \rev{\textbf{99.25}} & \rev{\textbf{99.10}} & \rev{\textbf{69.44}} & \rev{59.49} & \rev{60.45} \\
 & \rev{LiteCa-Hi (rank 3)} & \rev{80.46} & \rev{83.06} & \rev{70.04} & \rev{\textbf{95.75}} & \rev{96.02} & \rev{\textbf{99.25}} & \rev{\textbf{99.10}} & \rev{\textbf{69.44}} & \rev{59.45} & \rev{60.34} \\
\midrule
\multirow{11}{*}{Wan2.1} & \rev{Full-step} & \rev{80.61} & \rev{84.46} & \rev{65.21} & \rev{95.50} & \rev{97.97} & \rev{99.06} & \rev{98.25} & \rev{65.28} & \rev{63.76} & \rev{68.29} \\
\cmidrule(l){2-12}
 & \rev{TaylorSeer} & \rev{80.32} & \rev{84.13} & \rev{\textbf{65.08}} & \rev{95.45} & \rev{\textbf{97.88}} & \rev{\textbf{99.07}} & \rev{98.23} & \rev{62.50} & \rev{63.16} & \rev{\textbf{68.38}} \\
 & \rev{LiteCa-TS (rank 0)} & \rev{80.21} & \rev{84.08} & \rev{64.72} & \rev{95.43} & \rev{97.86} & \rev{99.02} & \rev{\textbf{98.25}} & \rev{62.50} & \rev{63.23} & \rev{68.08} \\
 & LiteCa-TS (rank 1) & \rev{80.29} & \rev{84.18} & \rev{64.73} & \rev{\textbf{95.47}} & \rev{97.82} & \rev{99.02} & \rev{\textbf{98.25}} & \rev{63.89} & \rev{63.18} & \rev{68.12} \\
 & LiteCa-TS (rank 2) & \rev{80.33} & \rev{84.20} & \rev{64.86} & \rev{95.38} & \rev{97.87} & \rev{99.05} & \rev{98.23} & \rev{63.89} & \rev{\textbf{63.26}} & \rev{68.18} \\
 & LiteCa-TS (rank 3) & \rev{\textbf{80.54}} & \rev{\textbf{84.42}} & \rev{65.05} & \rev{95.41} & \rev{97.84} & \rev{99.05} & \rev{98.23} & \rev{\textbf{66.67}} & \rev{63.23} & \rev{68.22} \\
\cmidrule(l){2-12}
 & \rev{HiCache} & \rev{80.55} & \rev{84.40} & \rev{65.15} & \rev{95.60} & \rev{98.02} & \rev{\textbf{98.96}} & \rev{98.30} & \rev{63.89} & \rev{\textbf{63.85}} & \rev{\textbf{68.39}} \\
 & LiteCa-Hi (rank 0) & \rev{80.42} & \rev{84.24} & \rev{65.13} & \rev{95.55} & \rev{97.97} & \rev{98.92} & \rev{\textbf{98.31}} & \rev{63.89} & \rev{63.32} & \rev{68.12} \\
 & LiteCa-Hi (rank 1) & \rev{80.39} & \rev{84.27} & \rev{64.84} & \rev{95.50} & \rev{98.04} & \rev{98.93} & \rev{\textbf{98.31}} & \rev{63.89} & \rev{63.44} & \rev{68.15} \\
 & \rev{LiteCa-Hi (rank 2)} & \rev{\textbf{80.58}} & \rev{84.43} & \rev{\textbf{65.18}} & \rev{95.60} & \rev{\textbf{98.07}} & \rev{98.95} & \rev{98.28} & \rev{\textbf{65.28}} & \rev{63.72} & \rev{68.09} \\
 & \rev{LiteCa-Hi (rank 3)} & \rev{80.48} & \rev{\textbf{84.44}} & \rev{64.65} & \rev{\textbf{95.66}} & \rev{98.04} & \rev{98.95} & \rev{98.28} & \rev{\textbf{65.28}} & \rev{63.74} & \rev{68.08} \\
\bottomrule
\end{tabular}}
\end{table}

\end{document}